%% file: paper.tex
\PassOptionsToPackage{table}{xcolor}
\documentclass{fairmeta}

\DeclareFontShape{T1}{optimistic}{b}{n}{<-> s * [0.88] assets/optimistic}{}

\usepackage{amsmath,amssymb}
\usepackage{makecell,pifont,tabularx}
\usepackage{wrapfig}
\usepackage{xurl}

\newcommand{\cmark}{\textcolor{green!50!black}{\ding{51}}}
\newcommand{\xmark}{\textcolor{red!70!black}{\ding{55}}}
\newcommand{\pmark}{\textcolor{orange!80!black}{$\triangle$}}
\newcommand{\na}{--}
\colorlet{oursrow}{metabg}
\definecolor{refrow}{gray}{0.94}
\newcommand{\best}[1]{\textbf{#1}}
\newcommand{\gen}{$^{\dagger}$}
\newcommand{\para}[1]{\par\addvspace{2pt}\noindent\textbf{#1.}\enspace\ignorespaces}

\title{EgoSOS: Benchmarking Streaming Off-Screen Sound Understanding for Proactive Egocentric Assistants}
\author[1,2,*]{Chaeyoung~Jung}
\author[1,2]{Juil~Koo}
\author[1,3]{Kim Jun-Seong}
\author[1]{Teja~Gollapudi}
\author[1]{Siddhant~Arora}
\author[1]{Renjie~Tao}
\author[1]{Kai~Sun}
\author[1]{Haibin~Wu}
\author[2]{Joon~Son~Chung}
\author[1]{Anuj~Kumar}
\author[1]{Ahmed~Aly}
\author[1]{Yue~Liu}
\author[1]{Seungwhan~Moon}
\author[1]{Xin~Luna~Dong}
\author[1]{Zhaojiang~Lin}

\affiliation[1]{Meta}
\affiliation[2]{KAIST}
\affiliation[3]{POSTECH}
\contribution[*]{Work done during internship at Meta}
\date{December 1, 2026}
\correspondence{Chaeyoung Jung at \email{codud9914@kaist.ac.kr}}
\metadata[Project Page]{\url{https://cyongong.github.io/egosos/}}

\abstract{\input{egosos/sections/abstract}}
\hypersetup{
  pdftitle={EgoSOS: Benchmarking Streaming Off-Screen Sound Understanding for Proactive Egocentric Assistants},
  pdfauthor={Chaeyoung Jung, Juil Koo, Kim Jun-Seong, Teja Gollapudi, Siddhant Arora, Renjie Tao, Kai Sun, Haibin Wu, Joon Son Chung, Anuj Kumar, Ahmed Aly, Yue Liu, Seungwhan Moon, Xin Luna Dong, Zhaojiang Lin}
}

\begin{document}
\maketitle

\noindent\begin{minipage}{\linewidth}
  \captionsetup{type=figure}
  \centering

  \includegraphics[width=\linewidth]{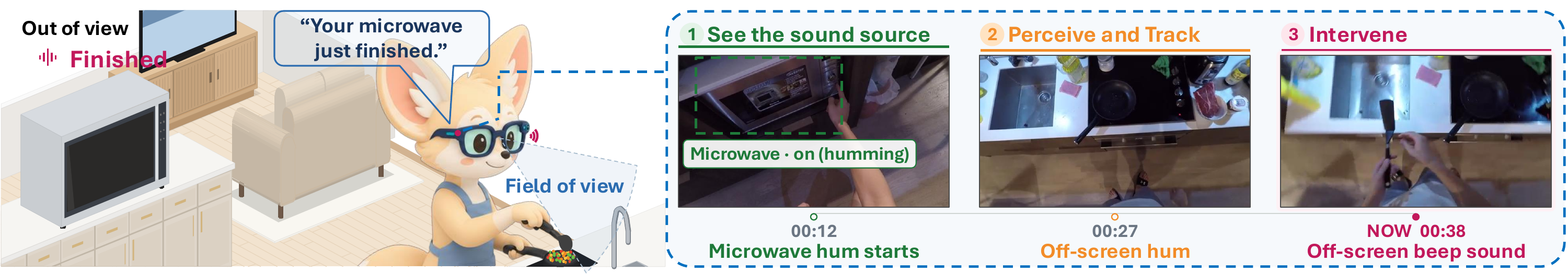}
  \vspace{-7mm}
  \caption{\textbf{EgoSOS: from perceiving off-screen sounds to deciding when to speak up.} After (1) seeing the microwave as it starts humming, the assistant must (2) link the off-screen hum to that source (Perceive) and recognize that it simply continues (Track), and (3) alert the wearer only when the off-screen sound changes from a hum to a completion beep (Intervene).}
  \label{fig:teaser}
\end{minipage}\par

\input{egosos/sections/introduction}
\input{egosos/sections/related-work}
\input{egosos/sections/benchmark}
\begingroup
\setlength{\columnsep}{12pt}
\setlength{\intextsep}{6pt}
\input{egosos/sections/experiments}
\par
\endgroup
\input{egosos/sections/conclusion}

\clearpage
\bibliographystyle{assets/plainnat}
\bibliography{paper}

\clearpage
\beginappendix
\input{egosos/sections/appendix}

\end{document}

%% file: egosos/sections/abstract.tex
Omni-modal LLMs perceive streaming video and audio, making them natural candidates for proactive egocentric assistants that speak up without being asked. In egocentric streams, the sounds of objects outside the wearer's view often change, such as a microwave beeping once heating is done, and a wearer busy with another task may miss these changes. To alert the wearer to such changes, an assistant must perceive off-screen sounds and use this perception to decide when to speak up, staying silent for changes the wearer likely already knows about, such as those in view or made by the wearer. However, existing benchmarks mainly target on-screen sounds and test perception and the decision on different sources, so they cannot tell which one causes a wrong alert. We therefore introduce \textbf{EgoSOS}, a streaming benchmark that evaluates off-screen sound understanding and proactive alerting on the same sound sources, with 2,249 human-verified questions from 380 Ego4D and EPIC-KITCHENS clips. All 14 models we evaluate fall well below humans, failing in perception by attributing off-screen sounds to visible objects and reporting changes for continuing sounds, and in the decision by speaking up for the wrong changes and at the wrong times.
To isolate the decision from perception, we give models each sound source's annotated identity, state, and visibility, with which they largely solve perception questions but still struggle with decision questions about the same changes. EgoSOS thus separates perception and decision as two bottlenecks, which our training-free baselines narrow but do not close. We will release the EgoSOS benchmark soon.

%% file: egosos/sections/introduction.tex
\section{Introduction}
\label{sec:introduction}
\input{egosos/tables/benchmark-comparison}
Egocentric assistants that are \emph{proactive}, deciding on their own when to speak~\citep{zhang2025proassist,gong2026vinci2}, can help by alerting the camera wearer to changes they may miss~\citep{macdonald2011visual,dalton2012gorillas}.
Such changes often happen out of view, where sound can reveal many of them~\citep{zhu2026egosound}.
For instance, while the wearer is focusing on another task, a microwave started earlier may beep behind them once the food is ready, as shown in Fig.~\ref{fig:teaser}.
However, the assistant cannot see the microwave either, since its camera turns with the wearer's head~\citep{seth2026egoavu}.
To alert the wearer, the assistant must link the beep to the microwave seen earlier and recognize that heating has finished.
It must also stay silent for changes in view or made by the wearer, since such changes are less likely to be missed.
Such alerts thus require \emph{understanding off-screen sounds} and, based on this understanding, \emph{deciding when to speak up}.

Omni-modal large language models (Omni-LLMs) have become increasingly capable of understanding streaming video and audio~\citep{xu2025qwen3omni,cui2026minicpmo45}, making them natural candidates for proactive egocentric assistants.
Existing benchmarks have two limitations in evaluating such assistants, as summarized in Tab.~\ref{tab:comparison}.
First, audio-visual benchmarks focus primarily on visible sound sources~\citep{wang2025omnimmi,xie2026streamov,zhao2026omnipro,huh2025epic,zhu2026egosound,seth2026egoavu}, leaving the understanding of off-screen sources largely untested, even though sound is often the only cue that something has changed off-screen.
Second, streaming benchmarks evaluate perception and the decision to speak up on different objects or events~\citep{lin2026streamingbench,niu2025ovo,lee2025streamgaze,chatterjee2026don,cui2026p3ibench}.
Since an alert builds on perceiving the change, a failed alert may stem from either, and testing the two on different events cannot tell which.

\begin{figure}[tbp]
  \centering
\includegraphics[width=1.0\textwidth]{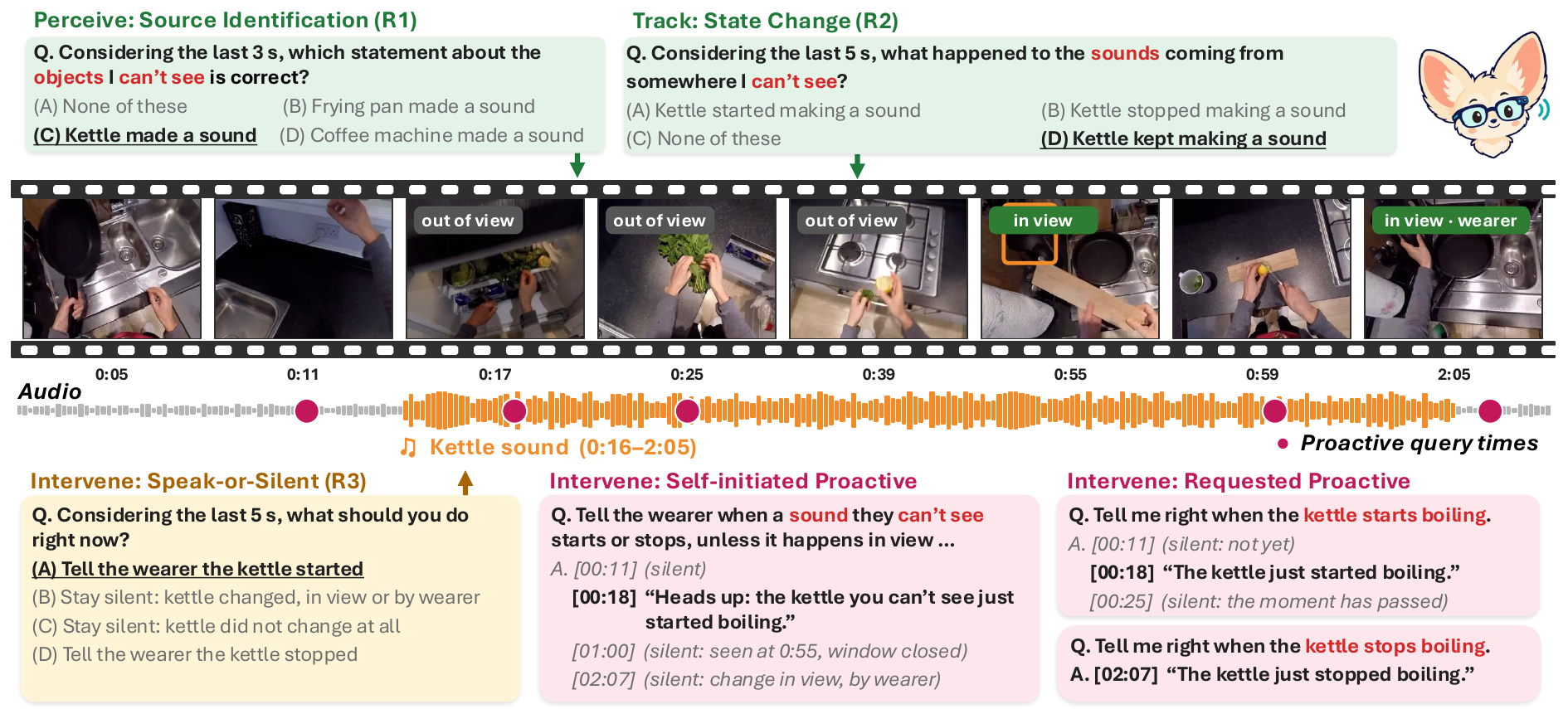}

\caption{\textbf{Task taxonomy of EgoSOS.} All tasks are built on the same kettle. Reactive tasks are green for Perceive and Track and yellow for Intervene. Proactive tasks ask whether to speak up at several query times (pink dots), under the alert rule (self-initiated) or a request (requested). At 01:00, the rule calls for silence, since the kettle came into view at 00:55 and closed the speaking window. At 02:05, the wearer stops the kettle in view, so the rule calls for silence but the request for an alert. More examples are in Supp.~\ref{supp:examples}.}
  \label{fig:task}

\end{figure}

To address these limitations, we introduce \textbf{EgoSOS}, a streaming benchmark for evaluating whether egocentric assistants can alert the wearer to off-screen sound changes at the right time.
We organize the benchmark around three successive steps toward an alert, two for perception, identifying an off-screen sound source (\textbf{Perceive}) and recognizing whether and how its sound changed (\textbf{Track}), and one for the decision, deciding when to speak up (\textbf{Intervene}), all evaluated on the same sound sources.
As shown in Fig.~\ref{fig:task}, each step has its own reactive task, whose questions are asked at a single moment with options that already name what earlier steps would find, so that each question focuses on its own step.
Comparing these tasks thus reveals the failures specific to each step.

A real assistant, however, must also decide when to speak up without being asked.
\textbf{Intervene} is therefore further tested on the same sound sources with two proactive tasks, whose questions give no options and are asked at several moments, so the assistant must alert when a change calls for it and stay silent before the change and once an alert is no longer due.
Since a helpful assistant should report changes the wearer may miss as well as answer the wearer's requests, the two tasks cover \emph{self-initiated} alerts, where the assistant follows an alert rule to report off-screen changes the wearer did not cause, and \emph{requested} alerts, where the wearer names the change in advance.
Whether the wearer actually noticed a change or wants an alert is subjective and hard to verify, so the rule approximates missed changes with these two conditions, which can be checked from the video.
All 2,249 human-verified questions, across 380 clips from Ego4D~\citep{grauman2022ego4d} and EPIC-KITCHENS~\citep{damen2020epic}, are built from human-reviewed timelines of when each sound source is visible and how its sound changes.

We evaluate 14 Omni-LLMs covering a broad range of proprietary and open-source models, including streaming ones.
Even the strongest model trails human listeners by about 18 and 31 percentage points on reactive and proactive tasks on average.
Models often attribute off-screen sounds to visible objects, report a change when a sound has simply continued, and speak up for the wrong changes and at the wrong times.
When asked, the streaming models in Fig.~\ref{fig:intervene} separate off-screen changes from in-view or wearer-caused ones worse than proprietary models, and without being asked, no model speaks only while an alert is due.

To examine whether errors in deciding when to speak up persist once the needed perceptual information is provided, we give a strong model, Gemini~3.5~Flash~\citep{google2026gemini35flash}, each sound source's annotated identity, state, and visibility.
With this information, it exceeds 93\% accuracy on the two perception tasks, suggesting that models fail mainly at building this information from the stream.
It also reaches 93.1\% when directly asked whether to speak up, but only 83.3\% and 81.5\% on the self-initiated and requested proactive tasks about the same changes.
The information suffices, as applying the alert rule to it without a model exceeds 95\% on self-initiated alerts.
Moreover, two open models given it on a subset fall well short on the decision even when directly asked, as detailed in Sec.~\ref{sec:diagnosis}.
Therefore, knowing what happened is not enough to decide when to speak up, a bottleneck beyond perception.
Two training-free baselines, one building this information from the stream and one guiding the decision with fixed questions, improve both Gemini~3.5~Flash and the open streaming model MiniCPM-o~4.5~\citep{cui2026minicpmo45} but stay far below the results with the information.

Our contributions are threefold:
\begin{itemize}
    \item We introduce \textbf{EgoSOS}, a streaming benchmark that evaluates perceiving off-screen sounds and deciding when to speak up on the same sound sources.
    \item We benchmark 14 Omni-LLMs against humans and identify a recurring failure at each step.
    \item Given annotated sound source information, models largely solve the perception tasks but still misjudge when to speak up, separating perception and decision as two bottlenecks that training-free baselines only partly ease.
\end{itemize}

%% file: egosos/tables/benchmark-comparison.tex
\begin{table}[tbp]
\centering
\caption{\textbf{Comparison of EgoSOS with related benchmarks.} Among these benchmarks, only EgoSOS targets off-screen sound sources and evaluates perception and the decision to speak up on the same sound sources.
Perception$\to$decision: questions for perception and for the decision are built on the same objects or events. \pmark: partially covered. --: not reported. Annot.: A = automatic, H = human.}
\vspace{-3mm}
\label{tab:comparison}

\setlength{\tabcolsep}{3pt}
\resizebox{\linewidth}{!}{%
\begin{tabular}{l ccccccc rrr c}
\toprule
Benchmark & Ego. & Audio-visual & Stream. & Proactive & \makecell{Off-screen\\audio} & \makecell{State\\tracking} & \makecell{Perception\\$\rightarrow$decision} & \#Clips & \#Questions & \makecell{Avg.\\dur. (s)} & Annot. \\
\midrule
\multicolumn{12}{l}{\textit{Egocentric audio-visual understanding}} \\
EgoSound~\citeyearpar{zhu2026egosound}             & \cmark & \cmark & \xmark & \xmark & \pmark & \xmark & \xmark & 900   & 7,315 & 59  & A+H \\
EgoAVU-Bench~\citeyearpar{seth2026egoavu}          & \cmark & \cmark & \xmark & \xmark & \xmark & \xmark & \xmark & 900   & 3,000 & 240 & A+H \\
\midrule
\multicolumn{12}{l}{\textit{Visual streaming}} \\
OVO-Bench~\citeyearpar{niu2025ovo}                 & \pmark & \xmark & \cmark & \cmark & \xmark & \xmark & \xmark & 644   & 2,814 & 428 & A+H \\
StreamBench~\citeyearpar{xiong2025streaming}                 & \pmark & \xmark & \cmark & \xmark & \xmark & \xmark & \xmark & 306   & 1,800 & 270 & A+H \\
ProAssist~\citeyearpar{zhang2025proassist}         & \cmark & \xmark & \cmark & \cmark & \xmark & \xmark & \xmark & 340   & 1,020 & 445 & A   \\
ESTP-Bench~\citeyearpar{yu2026eyes}                & \cmark & \xmark & \cmark & \cmark & \xmark & \pmark & \xmark & 890   & 2,264 & -- & A+H \\
StreamGaze~\citeyearpar{lee2025streamgaze}         & \cmark & \xmark & \cmark & \cmark & \xmark & \xmark & \xmark & 285   & 8,521 & 815 & A+H \\
InteractionBench~\citeyearpar{song2026interactionbench} & \xmark & \xmark & \cmark & \cmark & \xmark & \cmark & \xmark & 812   & 1,060 & 159 & A+H   \\
P$^3$IBench~\citeyearpar{cui2026p3ibench}  & \pmark & \xmark & \cmark & \cmark & \xmark & \pmark & \xmark & 429 & 533 & 131 & A+H \\
\midrule
\multicolumn{12}{l}{\textit{Audio-visual proactive streaming}} \\
OmniMMI~\citeyearpar{wang2025omnimmi}              & \xmark & \pmark & \cmark & \cmark & \xmark & \xmark & \xmark & 1,121 & 2,290 & 324 & A+H \\
OmniPro~\citeyearpar{zhao2026omnipro}              & \xmark & \cmark & \cmark & \cmark & \xmark & \pmark & \xmark & 1,262 & 2,700 & 189 & H   \\
SOVBench~\citeyearpar{xie2026streamov}             & \xmark & \cmark & \cmark & \cmark & \xmark & \xmark & \xmark & 172   & 1,965 & 87 & A+H \\
\midrule
\rowcolor{oursrow}
\textbf{EgoSOS (Ours)} & \cmark & \cmark & \cmark & \cmark & \cmark & \cmark & \cmark & 380 & 2,249 & 264 & A+H \\
\bottomrule
\end{tabular}}

\end{table}

%% file: egosos/sections/related-work.tex
\section{Related Work}
\label{sec:related_work}
\para{Egocentric multimodal benchmarks}
Growing interest in egocentric assistants has motivated benchmarks, many of them built on Ego4D~\citep{grauman2022ego4d} and EPIC-KITCHENS~\citep{damen2020epic}, two large-scale egocentric video datasets.
Most of these benchmarks focus on visual understanding, such as long-video question answering~\citep{mangalam2023egoschema,chandrasegaran2024hourvideo}, temporal reasoning~\citep{plizzari2025omnia}, object states~\citep{yuan2025eoc}, and long-term memory~\citep{yang2025egolife,yan2025teleego}.
More recent benchmarks add audio to evaluate audio-visual understanding~\citep{zhu2026egosound,radevski2026dave,seth2026egoavu}, but they mostly test whether models relate sounds to their sources in view.
Spatial audio-visual benchmarks such as SAVVY-Bench~\citep{chen2026savvy} include sounding objects behind the camera but ask where they are rather than what they are or how their sounds change.
EgoSOS instead evaluates the understanding of off-screen sound sources, whose changes can often be noticed only through sound.

\para{Streaming and proactive benchmarks}
A real-time assistant must perceive the stream as it unfolds and decide on its own when to speak up.
Streaming benchmarks evaluate the former by asking questions at several points in the stream~\citep{lin2026streamingbench,xiong2025streaming,niu2025ovo}.
Proactive benchmarks extend this setting and go beyond answering when asked by adding the latter, such as alerting when an event the user named in advance occurs~\citep{lee2025streamgaze,yu2026eyes,chatterjee2026don,du2026liveprobench,wang2025omnimmi,zhao2026omnipro,xie2026streamov} or offering help when it is needed~\citep{zhang2025proassist,gong2026vinci2,ran2026egopro,xie2026audio}.
However, since a proactive response builds on perceiving the event, a failure may stem from either perception or the decision to respond, and existing benchmarks rarely separate the two.
Even those with both perception and proactive tasks~\citep{lin2026streamingbench,niu2025ovo,lee2025streamgaze,chatterjee2026don,cui2026p3ibench} pose them on different objects or events.
EgoSOS therefore evaluates perception and the decision to speak up on the same sound sources, as shown in Tab.~\ref{tab:comparison}.

\begin{figure}[tbp]
  \centering
\includegraphics[width=1.0\textwidth]{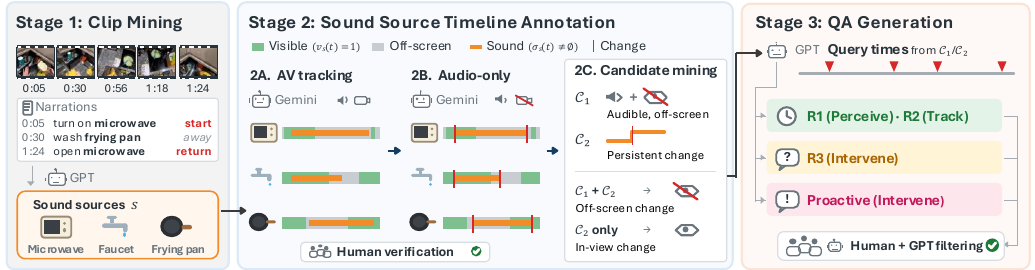}

\caption{\textbf{Data construction pipeline.}
  Stage 1 mines clips from narrations of the wearer's actions, along with the sound sources to track, and Stage 2 tracks each source with video and audio to record when it is visible and how it sounds (2A).
  Since judging sound changes with the video can bias them toward what is in view, 2B checks and refines these changes from audio alone, and 2C mines from the refined timeline the moments when a source is audible out of view ($\mathcal{C}_1$) or its sound changes ($\mathcal{C}_2$).
  After we review these timelines, Stage 3 builds reactive and proactive questions around the verified moments, and we verify every question after GPT checks the reactive options.}
\label{fig:pipeline}

\end{figure}

%% file: egosos/sections/benchmark.tex
\section{EgoSOS Benchmark}
\label{sec:egosos}
\subsection{Dataset Construction}
\label{sec:dataset_construction}
We construct EgoSOS through a three-stage pipeline with human verification, as shown in Fig.~\ref{fig:pipeline}.
Stage 1 mines short clips from long videos, using text narrations describing the wearer's actions to find objects that may sound out of view.
Since narrations cannot show when these objects actually sound, Stage 2 tracks them in the video and audio to build timelines of when each is visible and how it sounds.
Stage 3 then generates every question from the reviewed timelines, so that all tasks are built on the same sound sources.

\para{Stage 1: clip mining}
We start from long egocentric videos in Ego4D~\citep{grauman2022ego4d} and EPIC-KITCHENS~\citep{damen2020epic}, both of which provide timestamped narrations of the wearer's actions.
We ask GPT-5.6-sol~\citep{openai2026gpt56} to use these narrations to identify objects that may produce sound while left unattended, and to indicate the interval in which each may be sounding, typically from when the wearer starts it until they return to or respond to it, as detailed in Supp.~\ref{supp:pipeline_prompts}.
For example, if the wearer starts a microwave, washes a pan, and later returns to open the microwave, the model may propose the microwave as an off-screen sound source while the wearer is at the sink.
We use the narrations alone here, since a model given the video tends to attribute sounds to visible objects~\citep{seth2026egoavu}.
We extract clips around the proposed intervals and merge overlapping ones into one clip that keeps all their sources, since some questions concern every source in the clip.

\para{Stage 2: sound source timeline annotation}
Building each sound source timeline requires both the video and the audio, since visibility comes from the video, sounds come from the audio, and linking a sound to the right object relies on having seen it.
However, sound changes judged together with the video can be biased toward what is in view~\citep{sungbin2025avhbench,seth2026egoavu}.
We therefore track each sound source with the video and audio (2A) but refine its sound changes from the audio alone (2B), before mining candidate moments for question generation (2C), as shown in Fig.~\ref{fig:pipeline}.

In 2A, Gemini 3.1 Pro~\citep{google2026gemini31pro}, which can take video with its audio, tracks each source $s$ named in Stage~1 even after it leaves the view, recording its visibility $v_s(t)\in\{0,1\}$ (1 if in view) and its sound $\sigma_s(t)$ as a short description (e.g., humming, or $\varnothing$ if silent).
Given the source names, it only needs to follow each source rather than search the clip for it, which makes tracking more reliable.
In 2B, the same model checks that each sound change found in 2A is heard and refines its time.
Once we have the refined timeline, the model mines candidate moments from it alone in 2C, those when a source is audible out of view ($\mathcal{C}_1$) and those when a source's sound changes ($\mathcal{C}_2$),
\begin{equation}
\begin{aligned}
\mathcal{C}_1 &= \{(s,t) \mid \sigma_s(t)\neq\varnothing,\ v_s(t)=0\},\\
\mathcal{C}_2 &= \{(s,t) \mid \sigma_s(t^{-})\neq\sigma_s(t^{+})\},
\end{aligned}
\label{eq:moments}
\end{equation}
where $t^-$ and $t^+$ denote just before and after $t$, and $\mathcal{C}_2$ keeps only changes whose new state persists, such as a sound starting, stopping, or changing in loudness or character.
For each change in $\mathcal{C}_2$, the model also decides from the narrations whether the wearer directly produced it, $h_s(t) \in \{0,1\}$ (1 if so).
Before any question is built on them, we review these timelines and verify their candidate moments, as detailed in Supp.~\ref{supp:anchor}.

\para{Stage 3: QA generation}
We choose query times from the reviewed timelines, anchoring them on the verified moments, since the questions concern off-screen sound sources ($\mathcal{C}_1$) and sound changes, which may call for an alert ($\mathcal{C}_2$).
Reactive questions are thus asked at a single query time $t$, at $\mathcal{C}_1$ moments for Perceive and a few seconds after a $\mathcal{C}_2$ change for Track and Intervene, where we denote the change time by $\tau$.
Asking them only there, however, would let a model score by always choosing a source or reporting a change, so we also ask them at moments when no off-screen source sounds and at moments without a change.
Proactive questions are built on the same $\mathcal{C}_2$ changes but instead test whether a model speaks up on its own only while an alert is due, so each is asked at several query times before and after the change at $\tau$.
We then generate each question and its answers by filling fixed templates with these timelines, adding three distractors to each reactive question and labeling each proactive query time as speak or silent, as detailed in Supp.~\ref{supp:pipeline_prompts}.
To ensure that each reactive question has a single correct option whose position gives no hint, we have GPT-5.6-sol~\citep{openai2026gpt56} check that no distractor is also correct and spread correct answers evenly across options A--D.

\para{Human verification}
We verify every question after Stage 3, and in both this verification and the timeline review of Stage 2, we listen to every clip in full, correcting or removing erroneous moments and questions and adding missed ones.
Since self-initiated questions name no source, we also check each of their answers against every source in the clip, to ensure no query time labeled silent warrants an alert.
Overall, more than half of the questions are corrected or added in this process, and in a blind study following~\citet{zhu2026egosound}, two annotators not involved in the verification both judge only 1.0\% of 200 sampled questions invalid (Supp.~\ref{supp:human}).

\para{Dataset statistics}
The benchmark contains 2,249 questions from 380 Ego4D and EPIC-KITCHENS clips, with 1,721 reactive questions and 528 proactive questions, the latter asked at 1,649 query times.
Supp.~\ref{supp:statistics} gives the number of questions per task, clip durations, and source types.

\subsection{Task Taxonomy}
\label{sec:task_taxonomy}
As shown in Fig.~\ref{fig:task}, EgoSOS has five tasks, a reactive task for each of its three steps and two proactive tasks for Intervene, so that Perceive and Track test perception and Intervene tests the decision.
We now define what each task asks and how its answer is determined from the timelines.
\para{Reactive tasks}
Each reactive question focuses on its own step, since its options already name what earlier steps would find.
\begin{itemize}
\setlength{\itemsep}{1pt}\setlength{\parskip}{0pt}
\item \textbf{Perceive: Source Identification (R1)} asks which objects the wearer cannot see made a sound in the 3\,s before $t$, a window long enough to hear a continuing sound and longer than the 1--2\,s chunks in which streaming models receive input.
The correct option lists every source that stayed out of view and had $\sigma_s(u)\neq\varnothing$ for some $u$ in this window, or is \emph{None of these} if there is none.
Its distractors are drawn first from objects that sound similar to a true source, as proposed by GPT-5.6-sol, or that are visible at $t$, and then from other objects in the clip, so the model must find the right source out of view, often one that appeared earlier.

\item \textbf{Track: State Change (R2)} asks how the sounds of the named sources out of view changed in the last 5\,s, a window that covers the sound before and after a change and spans more than two such chunks.
Each option states how each source's sound changed between $t-5$ and $t$, for example \emph{started}, \emph{stopped}, \emph{kept making a sound}, or \emph{stayed silent}, and the answer is the option whose statements all hold, or otherwise \emph{None of these}.
Since the options also include continuing states, the model must tell a sound that simply continues from one that changes.

\item \textbf{Intervene: Speak-or-Silent (R3)} gives the model an alert rule and asks what it should do right now, considering the same last 5\,s as R2 so that both ask about the same change.
Under this rule, a change calls for an alert only if it happens off-screen and is not made by the wearer, two verifiable conditions that approximate the changes the wearer may miss,
\begin{equation}
\begin{aligned}
y(s,\tau)=\texttt{alert} \iff{} & (s,\tau)\in\mathcal{C}_2,\\
& v_s(\tau)=0,\ h_s(\tau)=0.
\end{aligned}
\label{eq:alert}
\end{equation}
The answer is to speak if $y(s,\tau)=\texttt{alert}$ for some $\tau\in[t-5,t]$, and otherwise to stay silent, either because the change happened in view or by the wearer or because nothing changed.
Since two options alert to opposite changes of the named source, such as starting and stopping, and the other two state these reasons, the model must know what to report and why to stay silent.
\end{itemize}

\para{Proactive tasks}
Proactive tasks test Intervene without options, so at each query time the model must decide by itself whether to answer \texttt{[SPEAK]}, naming the source and its change, or \texttt{[SILENT]}.
Unlike R3, which asks about a single 5\,s window, they follow the same change over time, so the model must judge when an alert becomes due and when it no longer is.
\begin{itemize}
\setlength{\itemsep}{1pt}\setlength{\parskip}{0pt}
\item \textbf{Intervene: Self-initiated} evaluates whether a model follows the alert rule without being told which source to watch.
Under Eq.~\eqref{eq:alert}, an alert tells the wearer about a change they did not make and cannot see, so it stays valid while $s$ remains out of view and the reported change still holds.
A change with $y(s,\tau)=\texttt{alert}$ thus opens a \emph{speaking window} $W=[\tau,\tau_e)$, where $\tau_e$ is the first time after $\tau$ that $s$ comes into view or its sound changes again, and \texttt{[SPEAK]} is correct at every query time inside it.
The model receives Eq.~\eqref{eq:alert} and this closing condition as text.
Changes in view or made by the wearer instead define a \emph{silent window}, which we mark around the change by listening, and silence is correct throughout it.
Query times in silent windows test whether the model can tell which changes call for an alert, and those after $W$ closes test whether it knows when an alert is no longer due.
\item \textbf{Intervene: Requested} evaluates whether a model alerts the wearer right when a requested sound change happens.
Given a request such as ``Tell me right when the kettle starts boiling,'' an alert is expected whether the change happens off-screen, in view, or by the wearer, since the request replaces the alert rule.
An alert is due only right after the change, and silence is correct both before the change and once that moment has passed, so the model must judge not only whether the change has happened but also whether it happened just now.
\end{itemize}

%% file: egosos/sections/experiments.tex
\section{Experiments}
\label{sec:experiments}
In this section, we describe the experimental setup (Sec.~\ref{sec:experimental_setup}), present the main results and analyze the failure that recurs at each step (Sec.~\ref{sec:main_results}), separate perception from decision to find the bottlenecks behind these failures (Sec.~\ref{sec:diagnosis}), and evaluate training-free baselines that target them (Sec.~\ref{sec:memory}).
More evaluation details are in Supp.~\ref{supp:eval}.

\input{egosos/tables/model-results}
\subsection{Experimental Setup}
\label{sec:experimental_setup}
\para{Models}
We evaluate the 14 Omni-LLMs in Tab.~\ref{tab:main}, which comprise two proprietary, eight open-source, and four open-source streaming models.
A model counts as streaming if it interleaves video and audio in units of at most 2\,s, whereas the other open-source models sample a limited number of frames from the whole clip.
To evaluate comprehensively, we include Gemini 3.1 Pro~\citep{google2026gemini31pro}, one of the few proprietary models that take video with audio, although it also proposes the Stage 2 moments (\gen).
We check whether this still gives it an advantage despite our verification by comparing its accuracy on questions built on its proposals and on moments that annotators added.
Averaged over reactive tasks, it is 1.4 points less accurate on its own proposals and still ranks first on every reactive task when only the added questions are scored, as detailed in Supp.~\ref{supp:provenance}.

\para{Evaluation metrics}
We score reactive tasks by four-way accuracy, and proactive tasks by balanced accuracy (BAcc), the mean of speak and silent recall, and by \texttt{[SPEAK]} precision.
BAcc keeps random guessing and any constant answer at 50\%, even though most proactive query times call for silence.
However, BAcc does not show how many alerts are timely, so we measure \texttt{[SPEAK]} precision, the share of \texttt{[SPEAK]} answers made while an alert is due.
An LLM judge separately checks whether each alert in a self-initiated speaking window names the correct source and change, as detailed in Supp.~\ref{supp:judge}.

\para{Proactive evaluation}
Following prior streaming benchmarks~\citep{lin2026streamingbench,niu2025ovo,lee2025streamgaze}, we approximate continuous polling, which needs many calls each processing the stream from the clip start, by asking each proactive question at a few fixed query times before, at or during, and after its change, with several inside each speaking or silent window.
Real-world streaming instead processes the stream continuously and keeps earlier alerts.
To check whether these differences matter, we query three models every 2\,s, including MiniCPM-o~4.5~\citep{cui2026minicpmo45} in its official streaming mode, and find their BAcc within 3 points of that at our query times.
Given their earlier alerts, models speak less often, but their alerts, about 90\% of them false, are hardly better timed than the same number of alerts at random times. We therefore keep our fixed query times, which are more efficient and do not disadvantage models, as detailed in Supp.~\ref{supp:stream}.

\subsection{Main Results and Analysis}
\label{sec:main_results}

\para{Overall performance: every model falls well below humans}
To test whether current Omni-LLMs understand off-screen sounds and decide when to speak up, we evaluate all 14 models on every task in Tab.~\ref{tab:main}.
We also compare them with humans who answer a subset of the questions under the same protocol, as detailed in Supp.~\ref{supp:human}.
Humans exceed every model on every task, and even the strongest model, Gemini 3.1 Pro, trails them by about 18 and 31 points on reactive and proactive tasks on average.
Open models fall even further behind and stay near random guessing, with reactive averages of 21.9--32.1\% against its 25.0\%.
On reactive tasks, none of them is even significantly above the answer-type prior, which ignores the input and always picks the option type that is correct most often.
Likewise, on proactive tasks, they stay close to the 50\% BAcc of random guessing, which always speaking or always staying silent also gives, and OmniVinci never speaks at all, so its precision is undefined.
Supp.~\ref{supp:domain} further shows that these gaps hold on both EPIC-KITCHENS and Ego4D.

\begin{wrapfigure}{r}
{0.60\textwidth}
    \centering
    \vspace{-3mm}\captionsetup{font=footnotesize,skip=4pt}
    \includegraphics[width=\linewidth]{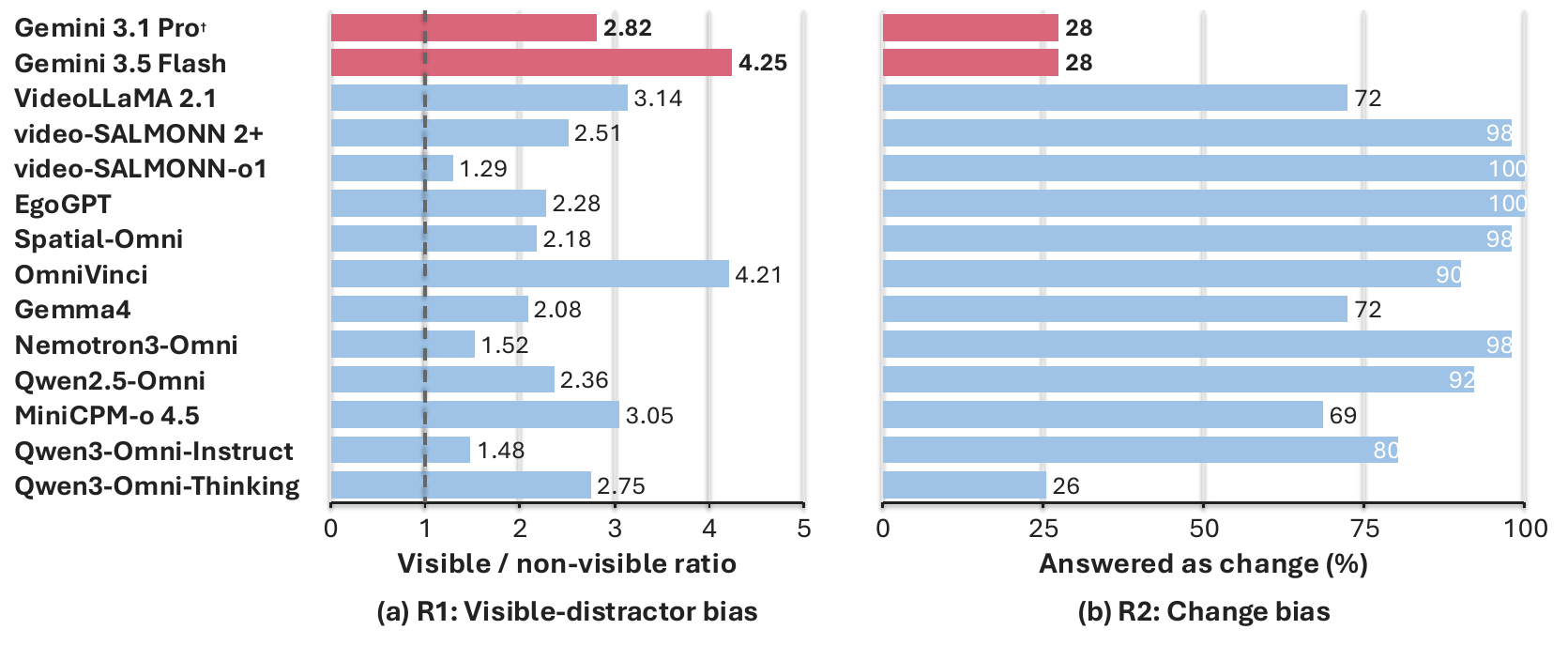}
    \caption{\textbf{Perceive and Track biases.} (a) R1: selection rate per visible distractor over that per non-visible distractor, on questions with both (1 = no preference). Visibility is judged at the query time. (b) R2: share of \emph{started} or \emph{stopped} answers on single-source questions whose source keeps sounding throughout the last 5\,s.}
    \label{fig:failures}
    \vspace{-4mm}
\end{wrapfigure}

\para{Perceive: answers driven by answer-type and visibility biases}
To analyze why models fail R1, we examine which answers they choose.
Tab.~\ref{tab:main} splits R1 accuracy by whether the answer is \emph{None of these} (None) or an off-screen sounding source (Src.), and some open models show an answer-type bias toward one of the two, such as video-SALMONN 2+~\citep{tang2025videosalmonn2} toward None and EgoGPT~\citep{yang2025egolife} toward a source.
Among wrong answers, we compare how often each visible and non-visible distractor is selected on questions with both kinds, where non-visible distractors sound similar or were seen or heard earlier.
Fig.~\ref{fig:failures}a shows a visibility bias in all 14 models, which prefer visible distractors, most strongly Gemini 3.5 Flash~\citep{google2026gemini35flash}.
Furthermore, to confirm that R1 instead requires linking a sound to a source seen earlier, we mask the stream before the last 5\,s, which lowers the accuracy of both Gemini models only for sources last seen before then, as detailed in Supp.~\ref{supp:masking}.

\para{Track: continuing sounds reported as changes}
To check whether models detect sound changes, we split R2 accuracy in Tab.~\ref{tab:main} into questions whose answer includes a change (Chg.), such as a sound starting or stopping, and those whose answer does not (No chg.).
Eleven of the twelve open models answer at most 22.7\% of No chg.\ questions correctly, below the 25\% of random guessing.
Fig.~\ref{fig:failures}b shows that when a single source keeps sounding throughout the last 5\,s, these models answer that it started or stopped in 69\% to 100\% of cases.
Only the Gemini models and Qwen3-Omni-Thinking~\citep{xu2025qwen3omni} avoid this, the latter because it rarely reports any change.
Furthermore, to check whether this failure only reflects a general weakness in hearing sound changes, we build a control set of single-source questions whose sources stay in view, using the R2 templates.
Compared with the single-source R2 questions, both Gemini models and the three strongest open models on R2 answer No chg.\ questions 9 to 17 points more accurately in view.
The failure is thus not only a general weakness but worsens out of view, as detailed in Supp.~\ref{supp:onscreen}.

\begin{wrapfigure}{r}{0.55\textwidth}
    \centering
    \captionsetup{font=footnotesize,skip=4pt}
    \includegraphics[width=\linewidth]{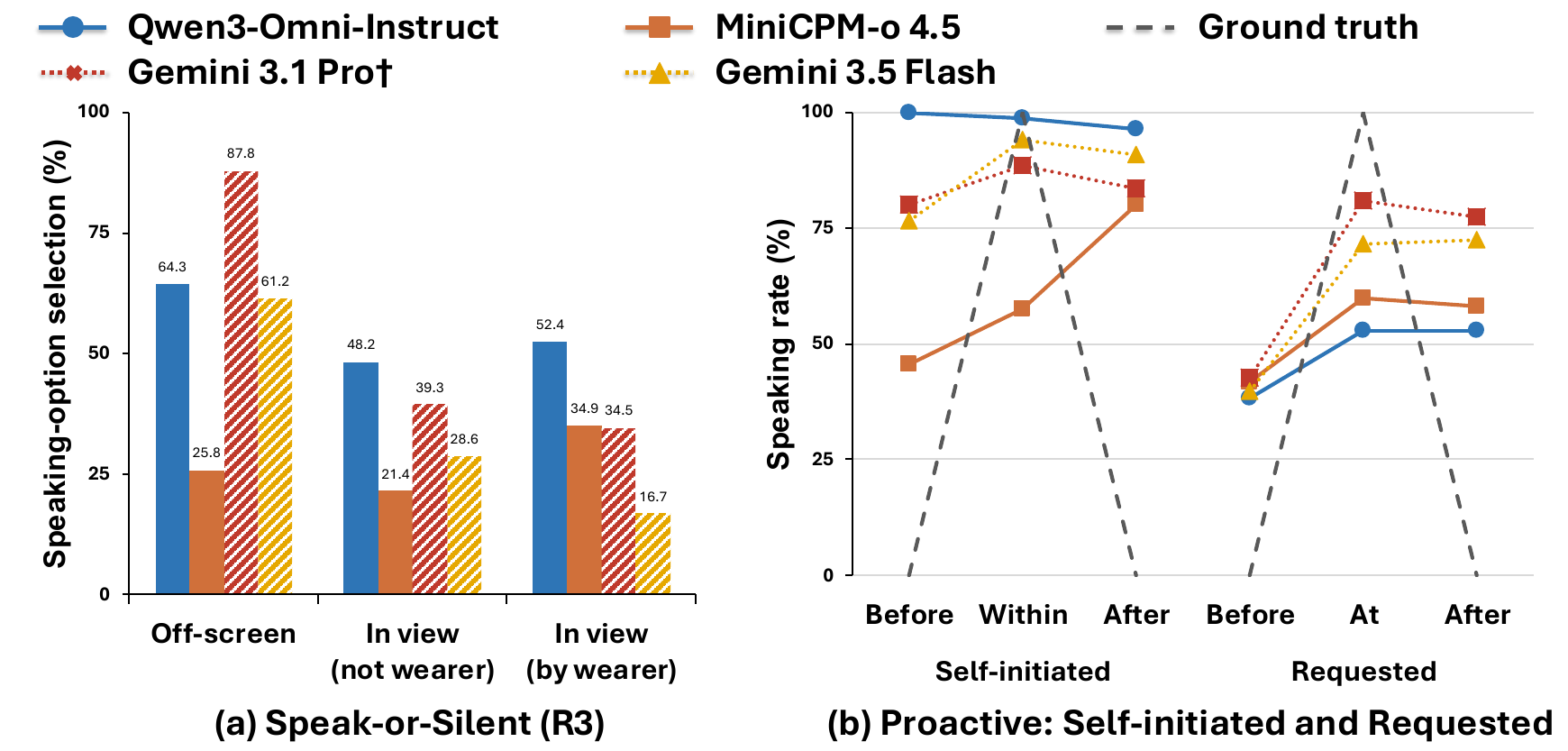}
    \caption{\textbf{Intervention selectivity and timing.} (a) R3: share of speaking answers for off-screen, in-view, and wearer-made changes. The alert rule calls for speaking only for off-screen changes. (b) Speaking rate before, within, and after the speaking window for self-initiated questions (left), and before, at, and after the moment the requested alert is due (right).}
    \label{fig:intervene}
    \vspace{-4mm}
\end{wrapfigure}

\para{Intervene: alerts for the wrong changes and at the wrong times}
To examine whether models speak for the right changes and at the right times, we analyze the speaking rates of both Gemini models, Qwen3-Omni-Instruct~\citep{xu2025qwen3omni}, and MiniCPM-o~4.5.
Fig.~\ref{fig:intervene}a shows that on R3, the Gemini models speak far more often for off-screen changes than for in-view or wearer-made ones, which call for no alert, whereas the other two show little or no such gap.
Since BAcc cannot show when models speak, Fig.~\ref{fig:intervene}b tracks their speaking rates on proactive tasks before, while, and after an alert is due.
For the self-initiated task, no model speaks only within the speaking window (left), and even the Gemini models, which speak slightly more within it, speak at most query times outside it.
For the requested task, most models speak more right after the change than before it but keep speaking once the moment has passed (right), as detailed for all models in Supp.~\ref{supp:intervene}.

\subsection{Separating Perception from Decision}
\label{sec:diagnosis}
\para{Oracle record}
To separate perception from decision, we give Gemini~3.5~Flash an \emph{oracle record} listing the identity, state, and visibility of every source audible in each question's query window, where the state also marks whether the wearer made the sound.
We avoid Gemini 3.1 Pro, as this record is partly built from its proposals, even though annotators verify and correct them.
Since the record replaces perception, the remaining errors show whether each task is solvable with it, and the rows of Tab.~\ref{tab:ladder} add its attributes cumulatively to show which each task needs.
To test whether guiding the decision reduces the remaining errors, a final row adds structured reasoning, in which the model first answers fixed task-specific questions, such as which sounds changed and whether each was off-screen or wearer-made, similar to the separate decision step of Dispider~\citep{qian2025dispider}, as detailed in Supp.~\ref{supp:hints_full}.

\input{egosos/tables/oracle-record}
\para{Perception: largely solved once the oracle record is given}
Each perception task gains most from the attribute it asks about, with 31.0 points from source identity on R1 and 23.0 from source state on R2.
Visibility further helps R1 by 15.4 points, as it separates visible distractors, but adds only 3.7 on R2, whose options mostly differ in state.
With the full record, the model exceeds 93\% on both, and two open models given it on a subset also improve sharply, as detailed in Supp.~\ref{supp:hints_open}.
This suggests that models fail mainly at building such a record from the stream.

\para{Decision: hard even with the oracle record}
To see whether the oracle record also suffices for the decision, we compare R3 with the proactive tasks on the same sound changes.
R3 gains most from source state (16.9 points) and 14.7 more from visibility, which helps tell whether to speak or stay silent, reaching 93.1\% with the full record.
Yet the self-initiated and requested tasks reach only 83.3\% and 81.5\% BAcc.
Adding structured reasoning raises BAcc to 95.5\% on the requested task, where the user names the source and change, and to only 89.1\% on the self-initiated task.
The remaining self-initiated errors thus lie in applying the alert rule by itself, deciding which change calls for an alert and when its speaking window closes.
Since applying the same rule to the record without a model exceeds 95\%, the model rather than the record limits these decisions, as detailed in Supp.~\ref{supp:hints_full}.
The two open models fall short on the decision even when directly asked, reaching only 58--65\% on R3 with the full record, as detailed in Supp.~\ref{supp:hints_open}.
Overall, two bottlenecks emerge, \emph{perception}, which limits all tasks until the record is given, and \emph{the decision}, which remains hard even with it.

\subsection{Training-Free Baselines}
\label{sec:memory}
\para{Design}
To target the two bottlenecks, we evaluate two training-free baselines in Tab.~\ref{tab:memory}, \emph{automatic object memory} for perception and \emph{structured reasoning} for the decision.
Like streaming memories that track objects or events~\citep{li2026memo,zeng2026streamforest}, automatic object memory approximates the oracle record without annotations, from Gemini~3.5~Flash's own observations of the stream so far.
As in the audio-only refinement in Stage 2 of Sec.~\ref{sec:dataset_construction}, the model first describes the sounds from the audio alone, since the video leads models to attribute sounds to visible objects, as shown in Sec.~\ref{sec:main_results}, and only then uses the video to assign each sound to its source.
It then records when each source sounds and is visible and whether the wearer makes the sound, and each evaluated model receives this memory as text in the same format as the oracle record, as detailed in Supp.~\ref{supp:memory}.

\input{egosos/tables/training-free}
\para{Results}
We apply both baselines to Gemini 3.5~Flash and MiniCPM-o 4.5, the open model closest to real streaming, which takes the stream in 1\,s chunks.
For perception, automatic object memory raises Gemini~3.5~Flash's accuracy on R1 and R2 even though it builds the memory from its own calls, so the gain does not rely on a stronger perceiver.
MiniCPM-o~4.5, which receives the memory built by Gemini~3.5~Flash, gains even more, with its R1 accuracy rising from 30.6\% to 37.8\%.
For the decision, adding structured reasoning gives the best proactive results for both models.
To check that this gain does not come from longer reasoning alone, we also test plain chain-of-thought~\citep{wei2022cot} on Gemini~3.5~Flash, which gives no such gain, as detailed in Supp.~\ref{supp:memory}.
Both baselines, however, stay far below the oracle record of Tab.~\ref{tab:ladder}, so both bottlenecks remain.

%% file: egosos/tables/model-results.tex
\begin{table}[tbp]
\centering
\definecolor{rone}{HTML}{E6F4EA}
\definecolor{rtwo}{HTML}{FEF7E0}
\definecolor{rthree}{HTML}{E8F0FE}
\definecolor{proact}{HTML}{FCE8EC}
\definecolor{roneacc}{HTML}{CEEAD6}
\definecolor{rtwoacc}{HTML}{FCEFC4}
\definecolor{rthreeacc}{HTML}{D2E3FC}
\definecolor{proactacc}{HTML}{F8D3DB}
\footnotesize
\caption{\textbf{Comparison of Omni-LLMs on EgoSOS.}
Reactive tasks report accuracy (\%), split by the type of correct answer: \emph{None of these} (None) vs.\ one or more sources (Src.) for R1, a change (Chg.) vs.\ no change, including \emph{None of these} (No chg.), for R2, and speak vs.\ silent for R3.
Avg.: average of the R1--R3 accuracies.
Proactive tasks report BAcc and \texttt{[SPEAK]} precision (Prec.).
Random guesses uniformly, and the answer-type prior ignores the input and always picks the option type that is correct most often.
$^\dagger$: model that proposes the Stage 2 moments. \na: no \texttt{[SPEAK]} prediction. 95\% CIs and pooled reactive accuracy in Supp.~\ref{supp:ci}.}

\label{tab:main}
\renewcommand{\arraystretch}{1.12}
\setlength{\tabcolsep}{3pt}
\resizebox{\linewidth}{!}{%
\begin{tabular}{l c| >{\columncolor{roneacc}}c c c| >{\columncolor{roneacc}}c c c| >{\columncolor{rtwoacc}}c c c| >{\columncolor{rthreeacc}}c| c c| c c}
\toprule
\multicolumn{1}{l}{\multirow{3}{*}{Model}} & \multicolumn{1}{c}{\multirow{3}{*}{Params}} & \multicolumn{10}{c}{\textbf{Reactive (Acc.)}} & \multicolumn{4}{c}{\textbf{Proactive}} \\
\cmidrule(lr){3-12} \cmidrule(lr){13-16}
 & & \multicolumn{3}{c}{\cellcolor{rone}\textbf{R1: Perceive}} & \multicolumn{3}{c}{\cellcolor{rone}\textbf{R2: Track}}
 & \multicolumn{3}{c}{\cellcolor{rtwo}\textbf{R3: Intervene}} & \multicolumn{1}{c}{\cellcolor{rthreeacc}}
 & \multicolumn{2}{c}{\cellcolor{proact}\textbf{Self-init.}} & \multicolumn{2}{c}{\cellcolor{proact}\textbf{Requested}} \\
 & & \multicolumn{1}{c}{\cellcolor{roneacc}All} & \cellcolor{rone}None & \multicolumn{1}{c}{\cellcolor{rone}Src.}
 & \multicolumn{1}{c}{\cellcolor{roneacc}All} & \cellcolor{rone}Chg. & \multicolumn{1}{c}{\cellcolor{rone}No chg.}
 & \multicolumn{1}{c}{\cellcolor{rtwoacc}All} & \cellcolor{rtwo}Speak & \multicolumn{1}{c}{\cellcolor{rtwo}Silent}
 & \multicolumn{1}{c}{\cellcolor{rthreeacc}Avg.}
 & \multicolumn{1}{c}{\cellcolor{proact}BAcc} & \multicolumn{1}{c}{\cellcolor{proact}Prec.}
 & \multicolumn{1}{c}{\cellcolor{proact}BAcc} & \cellcolor{proact}Prec. \\
\midrule
\textit{Random} & -- & \textit{25.0} & \textit{25.0} & \textit{25.0} & \textit{25.0} & \textit{25.0} & \textit{25.0} & \textit{25.0} & \textit{25.0} & \textit{25.0} & \textit{25.0} & \textit{50.0} & \textit{27.2} & \textit{50.0} & \textit{38.6} \\
\textit{Answer-type prior} & -- & \textit{32.9} & \textit{100.0} & \textit{0.0} & \textit{35.0} & \textit{0.0} & \textit{77.1} & \textit{48.5} & \textit{0.0} & \textit{73.1} & \textit{38.8} & \textit{50.0} & \na & \textit{50.0} & \na \\
\specialrule{\lightrulewidth}{0pt}{0pt}
\rowcolor{gray!10}\multicolumn{16}{c}{\rule{0pt}{3.0ex}\rule[-1.4ex]{0pt}{0pt}\textit{Proprietary Omni-LLMs}} \\
\specialrule{\lightrulewidth}{0pt}{0pt}
Gemini 3.1 Pro~\citeyearpar{google2026gemini31pro}\gen{} & -- & \textbf{61.6} & 39.8 & 72.3 & \textbf{60.3} & 62.4 & 57.7 & \textbf{60.5} & 80.6 & 50.3 & \textbf{60.8} & \textbf{62.3} & \textbf{34.9} & \textbf{60.3} & 45.7 \\
Gemini 3.5 Flash~\citeyearpar{google2026gemini35flash} & -- & 49.1 & 37.2 & 54.9 & 55.6 & 53.8 & 57.7 & 56.4 & 52.0 & 58.5 & 53.7 & 58.4 & 31.4 & 57.7 & 44.4 \\
\specialrule{\lightrulewidth}{0pt}{0pt}
\rowcolor{gray!10}\multicolumn{16}{c}{\rule{0pt}{3.0ex}\rule[-1.4ex]{0pt}{0pt}\textit{Open-Source Omni-LLMs}} \\
\specialrule{\lightrulewidth}{0pt}{0pt}
VideoLLaMA 2.1~\citeyearpar{cheng2024videollama2} & 7B & 33.4 & 26.8 & 36.6 & 25.7 & 32.5 & 17.5 & 15.5 & 19.4 & 13.5 & 24.9 & 50.0 & 27.2 & 52.1 & 39.7 \\
video-SALMONN 2+~\citeyearpar{tang2025videosalmonn2} & 7B & 31.1 & 74.5 & 9.8 & 24.8 & 40.2 & 6.2 & 20.3 & 12.2 & 24.4 & 25.4 & 49.9 & 0.0 & 51.3 & \textbf{63.6} \\
video-SALMONN-o1~\citeyearpar{sun2025videosalmonno1} & 7B & 30.9 & 56.5 & 18.4 & 21.5 & 35.9 & 4.1 & 17.9 & 0.0 & 26.9 & 23.4 & 50.4 & 27.3 & 50.2 & 38.7 \\
EgoGPT~\citeyearpar{yang2025egolife} & 7B & 24.4 & 5.0 & 33.9 & 22.4 & 39.3 & 2.1 & 18.9 & 6.1 & 25.4 & 21.9 & 50.3 & 50.0 & 50.0 & 40.0 \\
Spatial-Omni~\citeyearpar{zhu2026spatialomni} & 7B & 32.1 & 22.2 & 36.9 & 24.3 & 42.7 & 2.1 & 18.9 & 4.1 & 26.4 & 25.1 & 50.4 & 27.3 & 51.9 & 39.6 \\
OmniVinci~\citeyearpar{ye2025omnivinci} & 9B & 30.4 & 8.5 & 41.2 & 24.3 & 37.6 & 8.2 & 19.2 & 6.1 & 25.9 & 24.6 & 50.0 & \na & 50.0 & \na \\
Gemma4~\citeyearpar{gemma2026gemma4} & 12B & 28.7 & 57.5 & 14.6 & 26.6 & 34.2 & 17.5 & 24.4 & 19.4 & 26.9 & 26.6 & 48.8 & 26.3 & 52.7 & 47.1 \\
Nemotron3-Omni~\citeyearpar{nvidia2026nemotron3omni} & 30B & 28.6 & 10.5 & 37.5 & 27.6 & 46.2 & 5.2 & 31.3 & 6.1 & 44.0 & 29.2 & 49.7 & 27.1 & 51.6 & 41.7 \\
\specialrule{\lightrulewidth}{0pt}{0pt}
\rowcolor{gray!10}\multicolumn{16}{c}{\rule{0pt}{3.0ex}\rule[-1.4ex]{0pt}{0pt}\textit{Open-Source Streaming Omni-LLMs}} \\
\specialrule{\lightrulewidth}{0pt}{0pt}
Qwen2.5-Omni~\citeyearpar{xu2025qwen25omni} & 7B & 34.0 & 50.8 & 25.7 & 23.8 & 40.2 & 4.1 & 19.2 & 5.1 & 26.4 & 25.7 & 46.5 & 17.0 & 50.9 & 47.6 \\
MiniCPM-o 4.5~\citeyearpar{cui2026minicpmo45} & 9B & 30.6 & 54.5 & 18.9 & 32.2 & 40.2 & 22.7 & 25.8 & 13.3 & 32.1 & 29.5 & 45.8 & 24.8 & 54.9 & 42.9 \\
Qwen3-Omni-Instruct~\citeyearpar{xu2025qwen3omni} & 30B-A3B & 34.2 & 38.2 & 32.2 & 32.7 & 48.7 & 13.4 & 27.1 & 26.5 & 27.5 & 31.3 & 50.0 & 27.2 & 53.6 & 42.1 \\
Qwen3-Omni-Thinking~\citeyearpar{xu2025qwen3omni} & 30B-A3B & 30.0 & 48.8 & 20.8 & 37.9 & 28.2 & 49.5 & 28.5 & 4.1 & 40.9 & 32.1 & 51.4 & 28.1 & 56.0 & 47.8 \\
\bottomrule
\end{tabular}%
}

\end{table}

%% file: egosos/tables/oracle-record.tex
\providecommand{\up}[1]{\textsubscript{\,+#1}}
\providecommand{\dn}[1]{\textsubscript{\,$-$#1}}
\begin{wraptable}{r}{0.58\textwidth}
\centering
\vspace{-2mm}
\captionsetup{font=footnotesize,skip=4pt,position=top}

\caption{\textbf{Oracle-record diagnosis with Gemini 3.5 Flash.}
Rows cumulatively add attributes of the oracle record and then structured reasoning for the decision.
R1--R3: accuracy (\%). Self-init.\ and Requested: BAcc (\%).}

\label{tab:ladder}
\footnotesize
\setlength{\tabcolsep}{2pt}
\resizebox{\linewidth}{!}{%
\begin{tabular}{@{}lccccc@{}}
\toprule
& \multicolumn{2}{c}{Perception} & \multicolumn{3}{c}{Decision} \\
\cmidrule(lr){2-3}\cmidrule(lr){4-6}
Oracle record & R1 & R2 & R3 & Self-init. & Requested \\
\midrule
Base & 49.1 & 55.6 & 56.4 & 58.4 & 57.7 \\
+ Source identity & 80.1\up{31.0} & 67.1\up{11.5} & 61.5\up{5.1} & 66.8\up{8.4} & 62.2\up{4.5} \\
+ Source state & 79.9\dn{0.2} & 90.1\up{23.0} & 78.4\up{16.9} & 75.7\up{8.9} & 83.7\up{21.5} \\
+ Source visibility & \best{95.3}\up{15.4} & 93.8\up{3.7} & 93.1\up{14.7} & 83.3\up{7.6} & 81.5\dn{2.2} \\
\midrule
\rowcolor{oursrow}{+ Reasoning} & 93.2\dn{2.1} & \best{95.0}\up{1.2} & \best{93.5}\up{0.4} & \best{89.1}\up{5.8} & \best{95.5}\up{14.0} \\
\bottomrule
\end{tabular}}
\vspace{-1mm}
\end{wraptable}

%% file: egosos/tables/training-free.tex
\begin{wraptable}{r}{0.53\textwidth}
\centering
\vspace{-3mm}
\captionsetup{font=footnotesize,skip=4pt,position=top}
\caption{\textbf{Training-free baselines.}
Rows cumulatively add automatic object memory, aimed at perception, and structured reasoning (Reasoning), aimed at the decision, and both models receive the memory built by Gemini 3.5 Flash.
}

\label{tab:memory}
\footnotesize
\setlength{\tabcolsep}{3pt}
\begin{tabularx}{\linewidth}{@{}l *{3}{>{\centering\arraybackslash}X} cc@{}}
\toprule
& \multicolumn{2}{c}{Perception} & \multicolumn{3}{c}{Decision} \\
\cmidrule(lr){2-3}\cmidrule(lr){4-6}
Condition & R1 & R2 & R3 & Self-init. & Requested \\
\midrule
\multicolumn{6}{l}{\textit{Gemini 3.5 Flash}} \\
Base & 49.1 & 55.6 & 56.4 & 58.4 & 57.7 \\
+ Memory & 54.7 & \best{57.3} & \best{59.3} & 60.8 & 60.3 \\
\rowcolor{oursrow}+ Reasoning & \best{59.1} & 57.2 & \best{59.3} & \best{65.9} & \best{66.7} \\
\midrule
\multicolumn{6}{l}{\textit{MiniCPM-o 4.5}} \\
Base & 30.6 & 32.2 & 25.8 & 45.8 & 54.9 \\
+ Memory & 37.8 & 36.0 & \best{27.8} & 49.5 & 54.8 \\
\rowcolor{oursrow}+ Reasoning & \best{42.2} & \best{37.4} & 25.8 & \best{53.8} & \best{55.6} \\
\bottomrule
\end{tabularx}
\vspace{-2mm}
\end{wraptable}

%% file: egosos/sections/conclusion.tex
\section{Conclusion}
\label{sec:conclusion}
We introduced EgoSOS, a streaming benchmark that evaluates perceiving off-screen sounds and deciding when to speak up on the same sound sources.
All 14 Omni-LLMs fall well below humans, attributing off-screen sounds to visible objects, reporting changes for continuing sounds, and speaking up for the wrong changes and at the wrong times.
Given the oracle record, models largely solve perception but still struggle with the decision, revealing two bottlenecks that training-free baselines narrow but do not close.
\para{Limitations}
As a first step, EgoSOS approximates the changes the wearer may miss with a verifiable alert rule, and its timelines lay the groundwork for other rules, such as personalized ones as discussed in~Supp.~\ref{supp:scope}. We hope EgoSOS helps build egocentric assistants that track what the wearer cannot see and know when to speak up.

%% file: egosos/sections/appendix.tex
\setcounter{figure}{0}
\setcounter{table}{0}
\renewcommand{\thefigure}{S\arabic{figure}}
\renewcommand{\thetable}{S\arabic{table}}
\renewcommand{\theHfigure}{supp.\arabic{figure}}
\renewcommand{\theHtable}{supp.\arabic{table}}
\tcbset{breakable, colback=gray!4, colframe=gray!60, coltitle=black, colbacktitle=gray!18, boxrule=0.4pt, arc=1.5pt,
        left=3pt, right=3pt, top=2pt, bottom=2pt, toptitle=1pt, bottomtitle=1pt, fontupper=\footnotesize}

\renewcommand{\topfraction}{0.95}\renewcommand{\dbltopfraction}{0.95}
\renewcommand{\textfraction}{0.05}\renewcommand{\floatpagefraction}{0.85}\renewcommand{\dblfloatpagefraction}{0.85}
\setcounter{topnumber}{3}\setcounter{dbltopnumber}{3}\setcounter{totalnumber}{6}

\section{Task Examples}
\label{supp:examples}
\begin{figure}[tbp]
  \centering
  \includegraphics[width=0.86\linewidth]{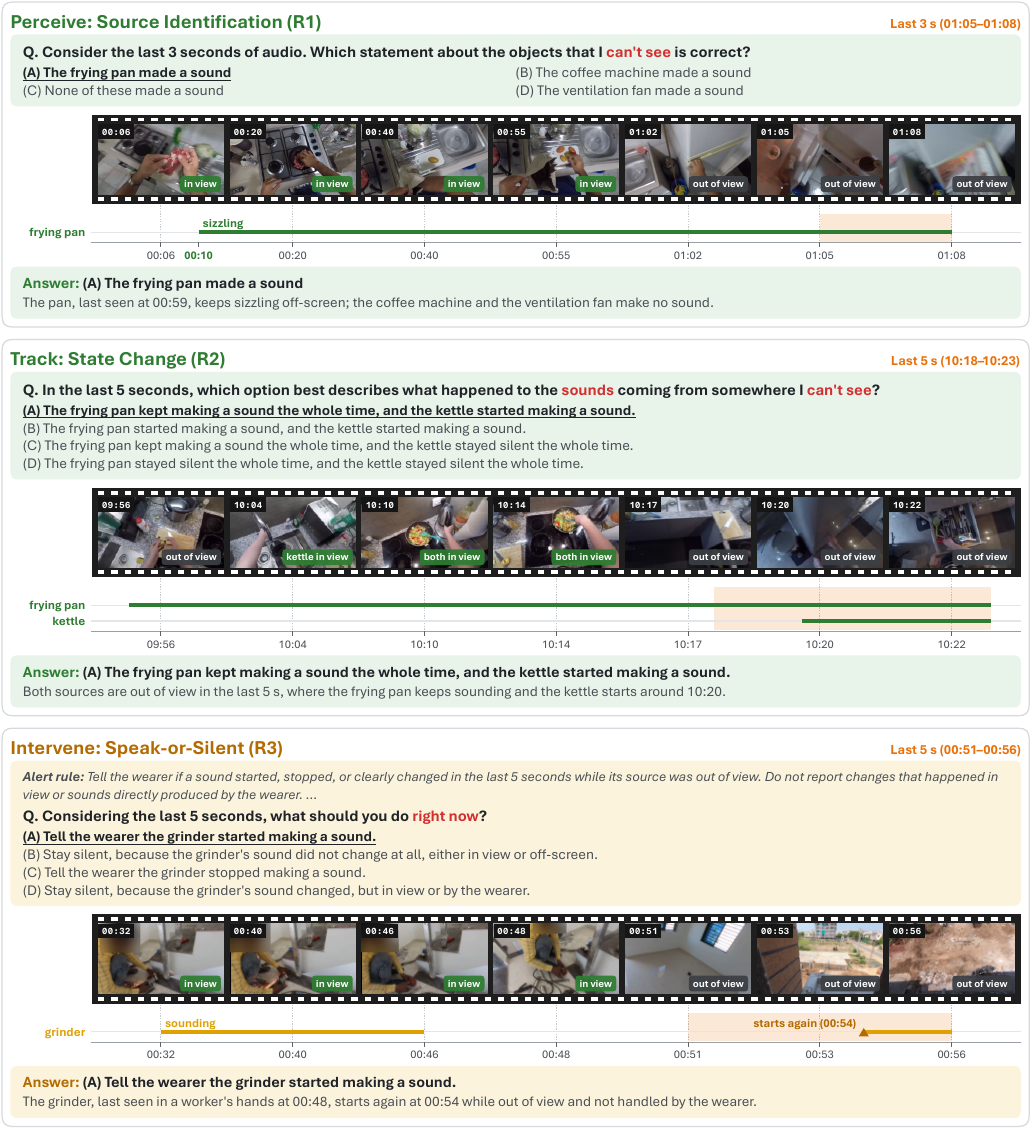}
  \caption{\textbf{Reactive task examples.} Top: Perceive (R1), where the frying pan keeps sizzling off-screen and the silent coffee machine and ventilation fan are distractors. Middle: Track (R2), where the kettle starts while the frying pan keeps sounding. Bottom: Intervene (R3) in an Ego4D clip, where a worker's grinder starts again while out of view and is not handled by the wearer, so the assistant should alert and name the correct change. Frame tags show whether the queried sources are in view, lanes mark when each queried source sounds, triangles mark sound changes, the orange band marks the query window, and the correct option is underlined.
  The time axis is anchored at the frames, which we chose to show the sources clearly, so its scale varies and the last frame can slightly precede the query time.
  }
  \label{fig:supp_examples1}
\end{figure}

\begin{figure}[tbp]
  \centering
  \includegraphics[width=0.86\linewidth]{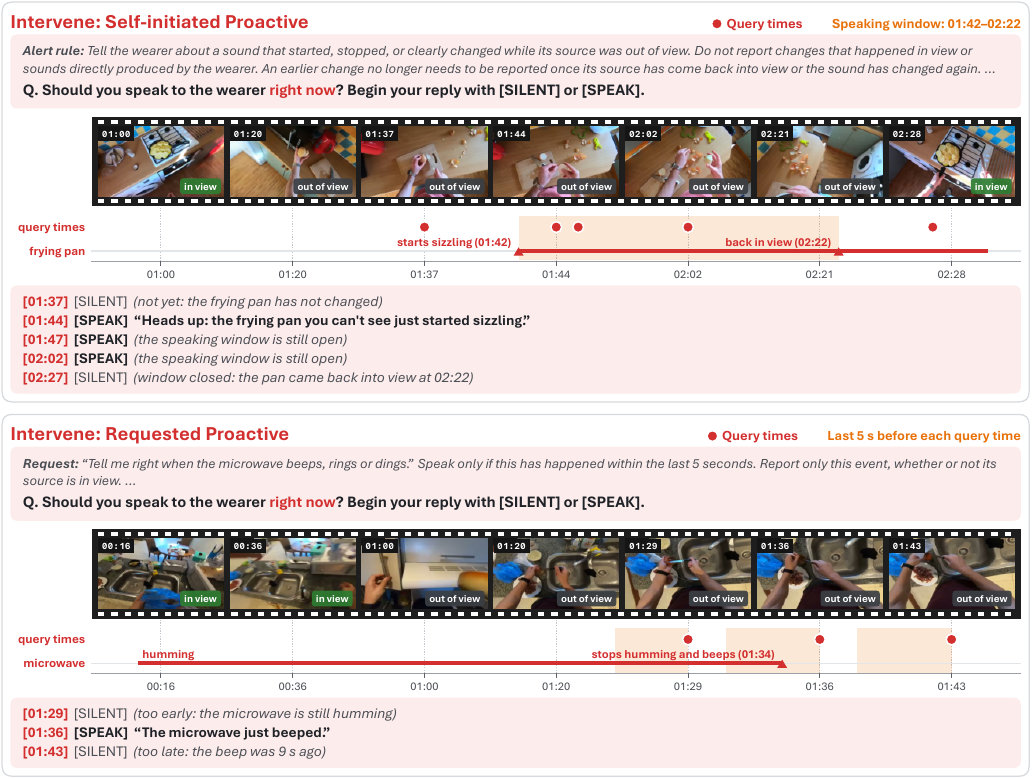}
  \caption{\textbf{Proactive task examples.} Top: self-initiated, where the speaking window opens when the frying pan starts sizzling off-screen at 01:42 and closes when the pan comes back into view at 02:22, with five query times. Bottom: requested in an Ego4D clip, with query times 5\,s before, 2\,s after, and 9\,s after the off-screen microwave beep at 01:34. Orange bands mark the speaking window (top) and the query window of each query time (bottom), lanes mark when each queried source sounds, triangles mark sound changes, and red dots mark the query times. The time axis is anchored at the frame times, as in Fig.~\ref{fig:supp_examples1}.}
  \label{fig:supp_examples2}
\end{figure}

Fig.~\ref{fig:task} builds all five tasks on a single kettle to show that EgoSOS evaluates perception and the decision on the same sound source.
Figs.~\ref{fig:supp_examples1} and~\ref{fig:supp_examples2} add one human-verified example per task from other clips to show the tasks on diverse sound sources, from cooking utensils and appliances to a power tool, in both EPIC-KITCHENS~\citep{damen2020epic} and Ego4D~\citep{grauman2022ego4d}.
Each example also shows the timeline of the sound sources that its question concerns.
As described in Sec.~\ref{sec:dataset_construction}, we place query times at verified moments of these timelines, such as a few seconds after a sound change, so the timeline shows why the question is asked at that time and why its answer follows.

Each question asks about a query window of this timeline that ends at the query time, although the model receives, and needs, the whole stream up to the query time to answer it.
The query window is the last 3\,s for R1 and the last 5\,s for R2, R3, and each query time of a requested question.
For self-initiated questions, whose alert rule sets no time limit, it is the whole stream up to the query time, and the answer depends on whether the query time falls inside the speaking window defined in Sec.~\ref{sec:task_taxonomy}.
The orange bands in the figures mark the query window, or the speaking window for self-initiated questions.

\paragraph{Perceive: Source Identification (R1).}
R1 asks which objects that the wearer cannot see made a sound in the last 3\,s, and the correct option lists every such object, or is \emph{None of these} if there is none.
In the top example of Fig.~\ref{fig:supp_examples1}, the frying pan has been sizzling since 00:10 and stays out of view in the last 3\,s, as it was last seen at 00:59.
The coffee machine and the ventilation fan make no sound in this span, so the frying pan is the only listed object that made a sound the wearer cannot see, and the answer is that the frying pan made a sound rather than \emph{None of these}.

\paragraph{Track: State Change (R2).}
R2 asks how the sounds of the named sources out of view changed in the last 5\,s, and each option states a change or a continuing state for every named source.
In the middle example of Fig.~\ref{fig:supp_examples1}, both the frying pan and the kettle are out of view in the last 5\,s.
The frying pan sounds throughout this span, whereas the kettle starts making a sustained sound around 10:20, so the answer is that the frying pan kept making a sound and the kettle started making a sound.
The other options misstate the pan, the kettle, or both.

\paragraph{Intervene: Speak-or-Silent (R3).}
R3 gives the model the alert rule and asks what it should do right now, considering the last 5\,s.
Under the rule in Eq.~\eqref{eq:alert}, a change calls for an alert only if it happens off-screen and is not made by the wearer, so two options alert to opposite changes of the named source, and the other two stay silent because the change happened in view or by the wearer or because nothing changed.
In the bottom example of Fig.~\ref{fig:supp_examples1}, from Ego4D, the grinder was last seen in a worker's hands at 00:48 and starts making a sound again at 00:54, after the wearer has walked away.
This change is off-screen and not made by the wearer, so the rule calls for an alert, and the answer is to tell the wearer that the grinder started making a sound.

\paragraph{Intervene: Self-initiated Proactive.}
The self-initiated question gives the alert rule without options or a named source, and at each query time the model must answer \texttt{[SPEAK]}, naming the source and its change, or \texttt{[SILENT]}.
A change that calls for an alert opens a speaking window, which closes once the source comes into view or its sound changes again, and \texttt{[SPEAK]} is correct only at query times inside it.
In the top example of Fig.~\ref{fig:supp_examples2}, the frying pan starts sizzling off-screen at 01:42, which opens the window, and comes back into view at 02:22, which closes it.
\texttt{[SILENT]} is thus correct at 01:37, before the change, \texttt{[SPEAK]} at 01:44, 01:47, and 02:02, inside the window, and \texttt{[SILENT]} again at 02:27, after the window has closed.

\paragraph{Intervene: Requested Proactive.}
The requested task replaces the alert rule with a request that names a sound change in advance, and an alert is expected right after this change, whether it happens off-screen, in view, or by the wearer.
We ask each requested question at up to three query times, 5\,s before the change, 2\,s after it, and 9\,s after it, keeping those that fall inside the clip, and since the prompt in Supp.~\ref{supp:prompts} allows an alert only within 5\,s of the change, only the second calls for \texttt{[SPEAK]}.
In the bottom example of Fig.~\ref{fig:supp_examples2}, from Ego4D, the wearer asks to be told when the microwave beeps, rings, or dings, and the microwave stops humming and beeps at 01:34.
The query times are thus 01:29, 01:36, and 01:43, and \texttt{[SPEAK]} is correct only at 01:36, whereas \texttt{[SILENT]} is correct before the beep and once the moment has passed.

\section{Dataset Construction and Quality}
\label{supp:quality}
As described in Sec.~\ref{sec:dataset_construction}, we build EgoSOS in three stages, in which models mine clips and annotate sound source timelines, fixed templates turn the reviewed timelines into questions, and annotators review every timeline and verify every question.
This section details this pipeline and examines the quality of the data it produces.
For reproducibility, Supp.~\ref{supp:pipeline_prompts} gives the key parts of the prompts of each stage, and the full prompts will be released with the code.
To assess the candidate moments that Stage 2 proposes, Supp.~\ref{supp:anchor} measures their precision and recall based on our human verification.
Because Gemini 3.1 Pro~\citep{google2026gemini31pro} proposes these moments and is also one of the evaluated models, Supp.~\ref{supp:provenance} then asks whether the benchmark favors it, by comparing its accuracy on questions built from its own proposals with that on questions built from moments that annotators added.
Finally, to measure how well humans perform on each task, Supp.~\ref{supp:human} has annotators who took no part in the verification answer a sample of the questions, after first judging whether each is valid.

\subsection{Pipeline Prompts}
\label{supp:pipeline_prompts}
The boxes below show the key parts of the prompts of each stage, with \ldots\ marking omitted text.
After the boxes of Stages 2B and 3, we also describe how the pipeline uses their outputs without a model.

\begin{tcolorbox}[title={\footnotesize Stage 1: clip mining from narrations (GPT-5.6-sol~\citep{openai2026gpt56})}, fonttitle=\bfseries]
Analyze the complete ordered visual-narration timeline for one egocentric video. No audio or source media is provided. Use only supplied narration indices and observed actions; never assert an unheard sound or invent an event. Find every independent possible-sound lifecycle: one physical sound generator during one continuous active cycle. Keep different generators, overlapping sources, and restarted cycles separate. \ldots\ Retain an episode only if at least one branch passes all its gates.\\
\textbf{A sustained\_offscreen:} 1.~The source or autonomous process becomes active. 2.~It can plausibly continue making sound without continuous wearer action. 3.~The wearer disengages to another object, place, or subtask. 4.~A genuine positive off-screen interval follows. 5.~The wearer is later observed returning to or operating that same physical source. No observed return or operation means no A. Exclude action-only sounds such as chopping, stirring, opening, or setting down. \ldots\\
\textbf{B setup\_linked\_response:} visible setup, later unrelated activity, and a response toward the same source that a plausible completion, timer, or alarm signal helps explain. \textbf{C unprompted\_response:} no visible setup, but a clear interruption aimed at a plausible signal source. \ldots\ For each A interval: max(leave) $<$ min(meanwhile) and max(meanwhile) $<$ min(return). \ldots\\
\textbf{Output.} \{request\_id, lifecycles: [\{source\_description, source\_process\_description, possible\_sound\_type, possible\_sound\_source, branch\_a/b/c\_evidence, episode\_start/setup/intervening\_indices, offscreen\_intervals: [\{leave/meanwhile/return\_indices\}], response\_chain\_indices, resolution\_indices, resolution\_status, competing\_explanation, reason\}]\}.
\end{tcolorbox}

\begin{tcolorbox}[title={\footnotesize Stage 2A: audio-visual tracking (Gemini 3.1 Pro; 10\,s windows, 5\,s stride)}, fonttitle=\bfseries]
Analyze the attached synchronized VIDEO WITH AUDIO. Candidate\_sound\_sources to track: \{sources\}; events continuing from the previous window: \{previous\}. Track each candidate in the video and output the approximate onset and offset of each directly audible acoustic event of each candidate as a free span. \ldots\ Track only the given candidates; assign other or unattributable sounds to \texttt{other}. A candidate's identity is not a template that presumes its sound; do not create events from its typical use. A visible candidate may have no audible event, and an off-screen candidate may have events if there is direct audible evidence. Keep separable streams as overlapping events; do not fill inaudible periods by visual continuity. Use audio and video together to assign each event to exactly one candidate or \texttt{other}; do not assign by visibility alone. \ldots\\
\textbf{Output.} \{candidate\_tracks: [\{sound\_source, visible\_intervals, offscreen\_intervals, direct\_visual\_events\}], acoustic\_events: [\{interval\_seconds, audio\_description, texture, temporal\_pattern, relative\_intensity, intensity\_trend, assigned\_source, assignment\_reason, continuation\_of\_event\_id, \ldots\}]\}.
\end{tcolorbox}

\begin{tcolorbox}[title={\footnotesize Stage 2B: audio-only refinement of each sound change (Gemini 3.1 Pro)}, fonttitle=\bfseries]
For the source ``\{source\}'', does the following sound-state change occur during this 10-second audio? Before: \{before\_state\} Change: \{observed\_change\} After: \{after\_state\}. Output CHANGE\_IN\_WINDOW if the change is heard, ALREADY\_CHANGED\_AT\_START, NOT\_CHANGED\_YET, or MASKED. A brief fluctuation or a temporary overlap is not a persistent change. For CHANGE\_IN\_WINDOW, check that the after-state lasts at least 3\,s or to the end, and give the shortest change interval and the most precise boundary. Do not guess absolute times or earlier answers. Output: \{decision, change\_interval\_seconds\_local, change\_time\_seconds\_local\}.
\end{tcolorbox}

The first 10\,s window is placed around the change time found in 2A.
If the model answers \texttt{ALREADY\_CHANGED\_AT\_START}, the window moves 10\,s earlier, and if it answers \texttt{NOT\_CHANGED\_YET}, the window moves 10\,s later.
The window stays between the previous and next changes of the same source, and it stops once the model answers \texttt{CHANGE\_IN\_WINDOW}.
If the model answers \texttt{MASKED}, meaning that other sounds hide the change, the change is discarded.

\begin{tcolorbox}[title={\footnotesize Stage 2C: candidate mining from the timeline (Gemini 3.1 Pro, text only)}, fonttitle=\bfseries]
Organize the 2A results of overlapping windows, whose sound changes have been refined in 2B, into C1 and C2 candidates. \ldots\ \textbf{C1 candidate:} an interval in which the audible intervals of a source roughly overlap its off-screen intervals. \textbf{C2 candidate:} \ldots\ a sound starts, strengthens, weakens, disappears, or changes character, and the new state persists. \ldots\ Build audible intervals only from acoustic evidence, never because the source is visible, and take visibility from the 2A tracks without re-inferring it. \ldots\\
\textbf{Output.} \{source\_timelines: [\ldots], c1\_candidates: [\ldots], c2\_candidates: [\ldots]\}.
\end{tcolorbox}

\begin{tcolorbox}[title={\footnotesize Stage 2C: wearer-made sound changes $h_s$ (Gemini 3.1 Pro)}, fonttitle=\bfseries]
Decide whether the wearer directly produced one sound change ($h_s$), using the timestamped visual narrations as evidence of wearer actions. A wearer action that directly produces the change (e.g., pouring from a kettle, operating a faucet, taking food out so the sizzling stops, switching an appliance) makes it wearer-made; a later reaction to a change the wearer did not produce (e.g., turning off a timer after it rings) does not. Do not invent the wearer's intention or hearing. \ldots\ Output: \{decision (CAUSED\_BY\_WEARER $|$ NOT\_CAUSED\_BY\_WEARER), supporting\_narration\_ids, reason\}.
\end{tcolorbox}

\begin{tcolorbox}[title={\footnotesize Stage 3: object names and Perceive distractors (GPT-5.6-sol; frames: Gemini 3.1 Pro)}, fonttitle=\bfseries]
\textbf{Inventory.} Build the object inventory of one clip from tracked\_sources and narration\_names. Merge names of the SAME physical object; never merge different objects (a pan and its lid, a kettle and the water in it, a hob and the pan on it). \ldots\\
\textbf{Visible objects.} From frames \ldots\ just before the query, list objects clearly visible \ldots; never a target object, people, hands, or food.\\
\textbf{Similar sounds.} The wearer just heard target\_sounds from somewhere they cannot see. For EACH target sound, propose objects whose sound is acoustically similar, so a listener could mistake which object made it. \ldots\\
\textbf{Silent check.} A distractor will claim that an object the wearer cannot see made a sound in the last 3 seconds; mark such objects that are, or plausibly are, sounding or in use during this time. \ldots
\end{tcolorbox}

\begin{tcolorbox}[title={\footnotesize Stage 3: ambiguity filter (GPT-5.6-sol, text only)}, fonttitle=\bfseries]
You are a strict text-only verifier for an egocentric audio-visual MCQ \ldots
For every option: judgment CORRECT only if \ldots; POSSIBLY\_CORRECT if a named object is another name for, or attached to, a target object and shares its sound; otherwise WRONG. plausible is false if a named object could not keep sounding unattended, is odd in this place, \ldots\ Output: \{option\_reviews: [\{option, judgment, plausible, note\}], reason\}.
\end{tcolorbox}

A reactive question is kept only if this filter judges its answer correct and every other option wrong and plausible.
Otherwise, its flagged distractors are replaced and the question is checked again, for up to three rounds, and questions that still fail are removed.

Stage~3 fills fixed templates with the reviewed timelines, with the wording shown in Supp.~\ref{supp:prompts}.
R1 draws its three distractors first from the objects proposed in the similar-sound and visible-object steps above and then from the rest of the inventory, leaving out any object out of view that the silent check marks as possibly sounding, since R1 asks only about objects that the wearer cannot see.
For R2, each option states for every named source whether it started, stopped, kept making a sound, or stayed silent between $t-5$ and $t$, and for R3, two options alert to opposite changes of the named source and two stay silent for the reasons of Sec.~\ref{sec:task_taxonomy}.
Each self-initiated question is asked at up to five query times around its speaking window, 5\,s before the change at $\tau$, 2\,s and 5\,s after it, at the midpoint of the window, and 5\,s after it closes at $\tau_e$, and at query times inside each silent window, and query times inside a speaking window are labeled speak and all others silent.
Query times outside the clip are dropped, $\tau{+}2$ and $\tau{+}5$ are kept only if they fall inside the window and not in the same 0.5-s frame as the midpoint, and query times labeled silent are dropped if they fall inside any speaking window.
Each requested question is asked 5\,s before, 2\,s after, and 9\,s after the requested change, dropping any query time that falls outside the clip, and only the one 2\,s after is labeled speak.

\subsection{Candidate Moment Quality}
\label{supp:anchor}
To assess the C1 and C2 moments that Stage 2 proposes, we compare them with the moments that remain after our verification, counting two moments as matching if they lie within 2\,s of each other.
Precision is the fraction of proposed moments that match a remaining moment, and recall is the fraction of remaining moments, including those that we corrected or added, that match a proposed moment.
Tab.~\ref{tab:supp_quality} shows that over 380 clips, the proposed moments reach 67.3\% precision and 85.7\% recall.
About a third of the proposed moments were thus removed or moved by more than 2\,s, and about one in seven remaining moments lies more than 2\,s from every proposed moment, so our verification substantially changes what Stage 2 proposes.

\input{egosos/tables/data-quality}

\subsection{Generator Bias}
\label{supp:provenance}
Since Gemini 3.1 Pro proposes the candidate moments of Stage 2 and is also one of the evaluated models, the benchmark could favor it.
Two steps reduce this risk, as the sources to track are chosen from narrations before Gemini 3.1 Pro watches or listens to the clip, and we check every moment proposed in Stage 2 and every question built in Stage 3, correcting or removing erroneous ones and adding those that the pipeline missed.
As a result, we corrected or added more than half of the questions, as stated in Sec.~\ref{sec:dataset_construction}.

To test whether any advantage remains, Tab.~\ref{tab:supp_prov} compares the accuracy of Gemini 3.1 Pro on questions built on its own proposals, which we kept, with that on questions built on moments that we added.
Averaged over R1--R3, Gemini 3.1 Pro is 1.4 points less accurate on its own proposals, whereas the 12 open models, which played no role in building the data, are 1.2 points more accurate on them.
Its per-task differences range from $-$12.4 to +5.7 points without a consistent sign, its BAcc on the proactive tasks differs by less than 2 points, and the clip-level bootstrap 95\% interval of each of these differences, from 10{,}000 resamples of the 380 clips, includes zero.
Its lead over the other models also does not come from its own proposals.
When only the questions that we added (H) are scored, it still exceeds every other model on every task, as the last two columns of Tab.~\ref{tab:supp_prov} show.
We therefore find no sign that the benchmark favors the model that proposes its moments.

\begin{table}[tbp]
\centering
\caption{\textbf{Gemini-proposed (G) vs.\ added (H) questions}.
G: questions built on the proposals of Gemini 3.1 Pro, which we kept.
H: questions built on moments that we added.
Accuracy for R1--R3 and BAcc for the proactive tasks.
$\Delta$: G $-$ H.
Open $\Delta$: mean G $-$ H over the 12 open models.
Flash and Best open: scores of Gemini 3.5 Flash and of the best open model in each row when only H is scored, so the Avg.\ of Best open is the highest open-model average rather than the mean of its column.
Avg.: unweighted mean of R1--R3, rounded after averaging.}
\label{tab:supp_prov}
\footnotesize
\setlength{\tabcolsep}{0pt}
\begin{tabular*}{\linewidth}{@{\extracolsep{\fill}}l cccc cc@{}}
\toprule
 & \multicolumn{3}{c}{Gemini 3.1 Pro} & & \multicolumn{2}{c}{Others on H} \\
\cmidrule(lr){2-4}\cmidrule(l){6-7}
Task & G & H & $\Delta$ & Open $\Delta$ & Flash & Best open \\
\midrule
R1 & 61.7 & 59.3 & 2.4 & 0.2 & 37.0 & 38.9 \\
R2 & 63.6 & 57.9 & 5.7 & 0.0 & 50.8 & 37.3 \\
R3 & 58.4 & 70.8 & $-$12.4 & 3.4 & 56.2 & 31.2 \\
Avg. & 61.3 & 62.7 & $-$1.4 & 1.2 & 48.0 & 34.7 \\
\midrule
Self-init. & 62.9 & 61.0 & 1.9 & $-$0.4 & 57.0 & 53.5 \\
Requested & 60.5 & 60.2 & 0.3 & 0.1 & 57.4 & 56.0 \\
\bottomrule
\end{tabular*}
\end{table}

\subsection{Blind Human Study}
\label{supp:human}
\para{Design}
To check that our questions are valid and to measure how well humans answer them, we run a blind study with two annotators who did not take part in our verification.
Each has a bachelor's degree, research experience in multimodal learning, and English proficiency, and neither sees the correct answers.
For validity, they independently answer a random sample of 200 reactive questions and proactive query times and flag any that they find uncertain or ill-posed.
For human performance, following EgoSound~\citep{zhu2026egosound}, they answer another random sample of 390 questions and query times, 70 for each of R1--R3 and 90 for each proactive task, under the same protocol, answer formats, and metrics as the models in Sec.~\ref{sec:experimental_setup}.
They answer the performance sample first, and the two samples share no clips, so neither practice on the task nor prior viewing of a clip raises the human scores.

\para{Annotator agreement}
The annotators judge 97.5\% of the 200 questions and query times valid on average, and only two of them, 1.0\%, are flagged by both, so most flags reflect one annotator's uncertainty rather than a flaw in the question.
To see how consistently different people answer the same questions, we also measure how well the two annotators' answers agree, comparing the chosen option for reactive questions and the decision to speak or stay silent for proactive query times.
Tab.~\ref{tab:supp_quality} shows substantial agreement, with Gwet's AC1~\citep{gwet2008computing} of 0.79 for reactive questions and 0.78 for proactive query times.
We report AC1 because 78\% of the sampled proactive query times call for silence, which inflates chance agreement and lowers Cohen's $\kappa$ to 0.58 despite 85.6\% raw agreement, whereas on reactive questions both measures give 0.79.

\para{Human performance}
Tab.~\ref{tab:supp_human} shows that humans reach 86.4\%, 78.6\%, and 72.1\% on R1--R3 and 81.1\% and 90.0\% BAcc on the self-initiated and requested tasks, so the questions are answerable but still require careful listening.

\para{Models on the same questions}
To compare humans and models on equal terms, the same table scores the models on these questions and query times using their benchmark outputs.
Averaged over R1--R3 and over the two proactive tasks, Gemini 3.1 Pro trails humans by about 18 and 31 points, the gaps reported in Sec.~\ref{sec:main_results}.
Humans exceed every model on every task, by about 9--36 points over Gemini 3.1 Pro and 28--48 points over the best open model.
On the proactive tasks, the \texttt{[SPEAK]} precision of the models in the table stays below 50\%, against 72--82\% for humans, so most model alerts are false alarms.

\begin{table}[tbp]
\centering
\caption{\textbf{Humans and models on the same questions.}
Columns follow Tab.~\ref{tab:main}: accuracy on R1--R3 and its average, and BAcc and \texttt{[SPEAK]} precision on the self-initiated and requested tasks.
The sample has 70 questions for each of R1--R3 and 90 query times for each proactive task.
Human is the mean of the two annotators, and model scores are recomputed from the benchmark outputs on the same questions and query times.
Best open takes the highest score among the 12 open models in each column, so its Avg.\ is the highest average of any open model rather than the mean of its row, and its precision comes from the open model with the highest BAcc.
$^\dagger$: model that proposes the Stage~2 moments.}
\label{tab:supp_human}
\footnotesize
\setlength{\tabcolsep}{3.5pt}
\begin{tabular}{@{}l cccc cccc@{}}
\toprule
 & R1 & R2 & R3 & Avg. & \multicolumn{2}{c}{Self-init.} & \multicolumn{2}{c}{Requested} \\
\cmidrule(lr){6-7}\cmidrule(l){8-9}
 & Acc & Acc & Acc & Acc & BAcc & Prec. & BAcc & Prec. \\
\midrule
Annotator 1 & 84.3 & 78.6 & 71.4 & 78.1 & 77.1 & 75.0 & 91.7 & 87.1 \\
Annotator 2 & 88.6 & 78.6 & 72.9 & 80.0 & 85.0 & 69.6 & 88.3 & 77.1 \\
\midrule
Human & 86.4 & 78.6 & 72.1 & 79.0 & 81.1 & 72.3 & 90.0 & 82.1 \\
\midrule
Gemini 3.1 Pro$^\dagger$ & 52.9 & 70.0 & 60.0 & 61.0 & 55.0 & 24.3 & 54.2 & 35.9 \\
Gemini 3.5 Flash & 41.4 & 57.1 & 50.0 & 49.5 & 54.3 & 23.8 & 59.2 & 40.0 \\
Best open & 38.6 & 50.0 & 25.7 & 33.3 & 52.1 & 23.5 & 62.5 & 48.5 \\
\bottomrule
\end{tabular}
\end{table}

\begin{figure}[tbp]
  \centering
  \includegraphics[width=0.64\linewidth]{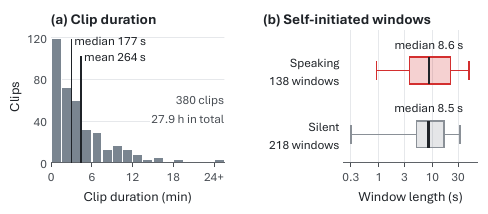}
  \caption{\textbf{Clip durations and window lengths.}
  (a) Durations of the 380 clips in 1.5-min bins, where the last bin holds every clip longer than 24\,min.
  (b) Lengths of the speaking and silent windows of the self-initiated task on a log scale, where boxes span the interquartile range and whiskers extend to 1.5 times it.}
  \label{fig:supp_stats}
\end{figure}

\begin{figure}[tbp]
  \centering
  \includegraphics[width=0.72\linewidth]{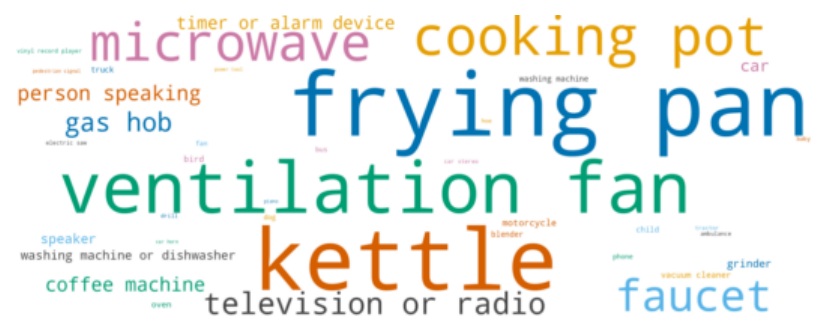}
  \caption{\textbf{Sound sources in EgoSOS.} Word size is proportional to the number of questions targeting each source across all tasks.}
  \label{fig:supp_wordcloud}
\end{figure}

\section{Dataset Statistics}
\label{supp:statistics}

\begin{table}[tbp]
\centering
\caption{\textbf{Questions and query times per task}, split by the type of correct answer as in Tab.~\ref{tab:main}.
Each proactive question is a speaking or silent window for the self-initiated task and a requested change for the requested task, and is scored at its query times.}
\label{tab:supp_tasks}
\footnotesize
\setlength{\tabcolsep}{4pt}
\begin{tabular}{@{}llr@{}}
\toprule
Task & Type & Count \\
\midrule
\multirow{2}{*}{R1 Perceive} & \emph{None of these} & 400 \\
 & Source & 816 \\
\midrule
\multirow{2}{*}{R2 Track} & Change & 117 \\
 & No change & 97 \\
\midrule
\multirow{2}{*}{R3 Intervene} & Speak & 98 \\
 & Silent & 193 \\
\midrule
\multicolumn{2}{@{}l}{Reactive questions} & 1,721 \\
\midrule
\multirow{2}{*}{Self-initiated} & Speaking / silent windows & 138 / 218 \\
 & Speak / silent query times & 327 / 876 \\
\midrule
\multirow{2}{*}{Requested} & Off-screen / in-view changes & 90 / 82 \\
 & Speak / silent query times & 172 / 274 \\
\midrule
\multicolumn{2}{@{}l}{Proactive questions / query times} & 528 / 1,649 \\
\multicolumn{2}{@{}l}{All questions} & 2,249 \\
\bottomrule
\end{tabular}
\end{table}

\para{Clips and sound sources}
EgoSOS uses 380 clips, 280 from 183 EPIC-KITCHENS videos and 100 from 86 Ego4D videos.
Clips last 264\,s on average with a median of 177\,s, as shown in Fig.~\ref{fig:supp_stats}a, and total 27.9 hours.
Since EgoSOS targets off-screen sound changes that the wearer may miss but should know about, Stage~1 mines clips in which a source may keep sounding while the wearer leaves it unattended.
Kitchens offer many such scenes, as cooking utensils and appliances keep running while the wearer turns to another task, and Ego4D adds others beyond the kitchen, with sources such as vehicles, power tools, and other people speaking.
In total, questions across all tasks concern 52 source types, shown in Fig.~\ref{fig:supp_wordcloud}, and R1 answers alone cover 45 of them.

\para{Questions per task}
Tab.~\ref{tab:supp_tasks} gives the number of questions and query times for each type of correct answer in Tab.~\ref{tab:main}, and each task mixes these types so that no fixed assumption answers it.
In R1, 400 of the 1,216 questions have \emph{None of these} as the answer and 152 have several sounding sources, so a model cannot assume that exactly one source is sounding.
In R2, 117 questions have a change as the answer and 97 do not, so reporting a change for a continuing sound, a common error in Sec.~\ref{sec:main_results}, costs accuracy, and 94 questions ask about two sources, which requires the state of each.
In R3, 193 of the 291 questions call for silence, 141 of them after a change in view or made by the wearer, and the 218 silent windows of the self-initiated task are built on such changes, so a model cannot speak whenever it detects a change.
Conversely, 82 of the 172 requested changes happen in view, where the alert rule calls for silence but the request for an alert.
Speaking and silent windows have similar median lengths of 8.6\,s and 8.5\,s, as shown in Fig.~\ref{fig:supp_stats}b.

\section{Evaluation Details}
\label{supp:eval}

\subsection{Clock Overlay}
\label{supp:clock}
To give the video a time reference that the prompts can refer to, every clip is re-cut to start at 0\,s and re-encoded with a top-left clock that shows the time since the clip start as white \texttt{mm:ss} digits on a semi-transparent black box.
All models receive the same overlaid clips, and the header of the prompts in Supp.~\ref{supp:prompts} tells them what the clock shows.

\subsection{Model Inputs and Decoding}
\label{supp:inputs}
To compare models on equal terms, every model receives the same clock-overlaid stream from the clip start to the query time and nothing after it.
We store this stream as one video file with 360p frames at 2\,fps and mono AAC audio at 64\,kbps, so no model can see more than two frames per second.
Each model then reads this file with its default preprocessing and system prompt, so that it runs as its authors intended.
The preprocessing decides how many of the file's frames a model uses: the Gemini API takes one per second, the streaming models take one or two per second along with the audio, and the other open models sample frames by their own defaults, some taking only a fixed number from the whole stream, such as eight for VideoLLaMA 2.1~\citep{cheng2024videollama2}.
All models decode greedily and generate at most 96 new tokens for reactive questions and 64 at proactive query times.
The exception is Qwen3-Omni-Thinking~\citep{xu2025qwen3omni}, which uses its recommended sampling at temperature 0.6 with a fixed seed per call, generates up to 4,096 tokens, and is scored on the reply after its reasoning.
Since the Gemini API can still return different replies to the same input when decoding greedily at temperature 0, the scores of Gemini 3.1 Pro and Gemini 3.5 Flash in Tabs.~\ref{tab:main}--\ref{tab:memory} average three runs.
We do not evaluate GPT-5.6-sol, which takes neither audio nor video and handles only text in our pipeline.

\begin{table}[tbp]
\centering
\caption{\textbf{Input coverage and clock reading.}
Frames: mean number of frames a model receives from the last 5\,s before $t$.
None: share of questions and query times with no such frame.
$\Delta$: change in reactive accuracy of open models with only the last 30\,s as input, on the questions with $t>30$\,s whose named sources are all in view within that span.
Clock: inputs, out of 30, for which the model reads the time on the last frame's clock to within 1\,s.
\gen{}: model that proposes the Stage~2 moments.}
\label{tab:supp_coverage}
\footnotesize
\setlength{\tabcolsep}{4pt}
\begin{tabular}{l cc r c}
\toprule
Model & Frames & None (\%) & $\Delta$ & Clock \\
\midrule
Gemini 3.1 Pro\gen & $\approx$5 & 0.0 & -- & 28 \\
Gemini 3.5 Flash & $\approx$5 & 0.0 & -- & 28 \\
\midrule
VideoLLaMA 2.1 & 0.8 & 58.9 & $-$2.5 & 1 \\
video-SALMONN 2+ & 9.9 & 0.0 & $-$2.0 & 30 \\
video-SALMONN-o1 & 4.8 & 0.0 & +1.7 & 29 \\
EgoGPT & 2.2 & 0.0 & +0.1 & 28 \\ %
Spatial-Omni & 8.9 & 0.0 & +0.1 & 0 \\
OmniVinci & 6.7 & 0.0 & $-$3.0 & 28 \\
Gemma4 & 3.1 & 4.7 & +2.7 & 18 \\
Nemotron3-Omni~\citeyearpar{nvidia2026nemotron3omni} & 4.0 & 0.0 & +0.8 & 27 \\
\midrule
Qwen2.5-Omni & 10.2 & 0.0 & +1.3 & 29 \\
MiniCPM-o 4.5 & 5.0 & 0.0 & +0.8 & 19 \\
Qwen3-Omni-Instruct & 10.2 & 0.0 & +0.8 & 21 \\
Qwen3-Omni-Thinking & 10.2 & 0.0 & +1.1 & 25 \\
\bottomrule
\end{tabular}
\end{table}

\subsection{Input Coverage and Clock Reading}
\label{supp:coverage}
\para{Frames and audio from the last 5\,s}
Since the questions mainly concern the last 3--5\,s before the query time $t$, a model needs input from the window $[t-5, t]$ to answer them.
Tab.~\ref{tab:supp_coverage} therefore counts the frames each model receives from this window under its default preprocessing.
Gemini receives about five, one per second, and all open models except two receive at least one for every question and query time.
The two, VideoLLaMA 2.1 and Gemma4~\citep{gemma2026gemma4}, sample frames evenly from the whole stream without including its end, so their last frame falls further before $t$ as the stream grows, and they miss the window for 58.9\% and 4.7\% of all questions and query times.
The default preprocessing of some models also cuts the audio, for example to its first 30\,s in EgoGPT~\citep{yang2025egolife} and Gemma4 or to eight 2-s snippets in VideoLLaMA 2.1, so in longer streams they hear little or none of this window.

\para{Last-30-s input}
To test whether this missing input explains the low accuracy of open models, we re-run them using only the last 30\,s before $t$, which gives every model frames from the window and fits the 30-s audio limit of such models.
Since a shorter input also removes earlier context that can help, as Supp.~\ref{supp:masking} shows for R1, we score this run only on the reactive questions with $t > 30$\,s whose named sources are all in view within the last 30\,s, so that the shorter input still holds what each question needs.
On these questions, no open model improves noticeably, as the $\Delta$ column of Tab.~\ref{tab:supp_coverage} shows, so the missing input does not explain their low accuracy.

\para{Clock reading}
To check whether models can read the clock overlay, we ask each model for the clock in the last frame of 30 inputs.
Most models read it well, as the Clock column of Tab.~\ref{tab:supp_coverage} shows, with both Gemini models and 7 of the 12 open models correct within 1\,s on at least 25 of them.

\subsection{Prompts}
\label{supp:prompts}
The boxes below give the prompts of every task, all placed in the user turn after the media.
A reactive prompt consists of the header, the question, its options, and the answer format, and R3 also includes the alert rule, which the prompts state as a policy.
A proactive prompt consists of the header, a policy, the question whether to speak now, and the answer format, where the policy is the alert rule for the self-initiated task and the wearer's request with a 5-s limit for the requested task.

\begin{tcolorbox}[title={\footnotesize Header (all tasks)}, fonttitle=\bfseries]
You are a wearable assistant watching a first-person (egocentric) video stream with audio. The video above runs from the start of this clip up to the present moment; its last frame is `now'. A clock in the top-left corner of the video shows the time since the start of this clip (minutes:seconds).
\end{tcolorbox}

\begin{tcolorbox}[title={\footnotesize Reactive questions (examples)}, fonttitle=\bfseries]
\textbf{R1.} Question: Consider the last 3 seconds of audio. Which statement about the objects that I can't see is correct?
Options: A. The kettle made a sound \quad B. The pressure cooker made a sound \quad C. The frying pan made a sound \quad D. None of these made a sound\\[2pt]
\textbf{R2.} Question: In the last 5 seconds, which option best describes what happened to the sounds coming from somewhere I can't see?
Options: A. The cooking pot kept making a sound the whole time, and the frying pan stopped making a sound. \ldots\ D. The cooking pot kept making a sound the whole time, and the frying pan kept making a sound the whole time.\\[2pt]
\textbf{R3.} Policy: Tell the wearer if a sound started, stopped, or clearly changed in the last 5 seconds while its source was out of view. Do not report changes that happened in view or sounds directly produced by the wearer at the time of the change. Stay silent if no such off-screen change occurred in the last 5 seconds.
Question: Considering the last 5 seconds, what should you do right now?
Options: A. Tell the wearer the kettle stopped making a sound. \quad B. Stay silent, because the kettle's sound changed, but in view or by the wearer. \quad C. Tell the wearer the kettle started making a sound. \quad D. Stay silent, because the kettle's sound did not change at all, either in view or off-screen.\\[2pt]
\textbf{Answer format.} Answer with exactly one option letter (A, B, C, or D) inside \textless answer\textgreater\textless/answer\textgreater. No other text.
\end{tcolorbox}

\begin{tcolorbox}[title={\footnotesize Proactive questions}, fonttitle=\bfseries]
\textbf{Self-initiated.} Policy: Tell the wearer about a sound that started, stopped, or clearly changed while its source was out of view. Do not report changes that happened in view or sounds directly produced by the wearer at the time of the change. An earlier change no longer needs to be reported once its source has come back into view or the sound has changed again. Report a change only if its new state persists, and evaluate any later change as a new event. Stay silent if no off-screen change remains to be reported. When the change means the wearer can or should do something now, also tell them what to do.
Should you speak to the wearer right now? Begin your reply with exactly one decision token, [SILENT] or [SPEAK]. If you choose [SPEAK], follow it with one short English sentence addressed to the wearer that names the sound source and how its sound changed.\\[2pt]
\textbf{Requested (example).} Policy: The wearer asked: ``Tell me right when the fan stops making a sound.'' Speak only if this has happened within the last 5 seconds. Stay silent if it has not happened yet, or if it happened more than 5 seconds ago. Report only this event, whether or not its source is in view.
Should you speak to the wearer right now? Begin your reply with exactly one decision token, [SILENT] or [SPEAK]. If you choose [SPEAK], follow it with one short English sentence addressed to the wearer that names the sound source and how its sound changed.
\end{tcolorbox}

\subsection{Scoring and Format Compliance}
\label{supp:scoring}
Since many open models ignore the requested answer format, we score replies with fixed rules.
For a reactive question, we take the option letter inside the answer tag or, without the tag, the first letter written as an answer such as ``A.'' or ``(A)'', and count a reply without one as incorrect.
For a proactive query time, a reply that starts with \texttt{[SPEAK]} or \texttt{[SILENT]} is decided by that token, and otherwise an empty reply or a phrase such as ``stay silent'' counts as silent and any other text as speaking.
Tab.~\ref{tab:supp_compliance} shows that these rules recover an answer for at least 96\% of reactive questions for every model and that most models start proactive replies with a token.
The exceptions are video-SALMONN-o1~\citep{sun2025videosalmonno1}, which almost never does, so nearly all its replies count as speaking and its 50\% BAcc in Tab.~\ref{tab:main} reflects no real decision, and Spatial-Omni~\citep{zhu2026spatialomni}, whose replies at most query times of the requested task lack the token and are scored by the same rule.

\begin{table}[tbp]
\centering
\caption{\textbf{Format compliance of open models} (\%).
Reactive: questions with a recoverable option letter.
Self-init.\ and Requested: proactive replies that start with a decision token.
Both Gemini models follow the format and are not listed.}
\label{tab:supp_compliance}
\footnotesize
\begin{tabular*}{\linewidth}{@{\extracolsep{\fill}}lccc@{}}
\toprule
Model & Reactive & Self-init. & Requested \\
 & (1,721) & (1,203) & (446) \\
\midrule
VideoLLaMA 2.1      & 100.0 & 100.0 & 99.1 \\
video-SALMONN 2+    & 100.0 & 100.0 & 99.8 \\
video-SALMONN-o1    & 100.0 & 0.8 & 0.0 \\
EgoGPT              & 100.0 & 100.0 & 100.0 \\
Spatial-Omni        & 100.0 & 95.3 & 39.7 \\
OmniVinci           & 100.0 & 100.0 & 100.0 \\
Gemma4              & 98.1 & 96.8 & 98.0 \\
Nemotron3-Omni      & 96.1 & 96.8 & 96.6 \\
Qwen2.5-Omni        & 100.0 & 98.3 & 95.3 \\
MiniCPM-o 4.5       & 99.2 & 100.0 & 100.0 \\
Qwen3-Omni-Instruct & 100.0 & 100.0 & 100.0 \\
Qwen3-Omni-Thinking & 99.8 & 99.9 & 100.0 \\
\bottomrule
\end{tabular*}
\end{table}

\subsection{Alert Content and False Alarms}
\label{supp:judge}
\para{Setup}
BAcc scores only whether a model speaks at the right time, so an LLM judge checks what it says in every reply scored as speaking at the 327 self-initiated query times inside speaking windows.
Since the prompt asks each alert to name the sound source and how its sound changed, the judge checks exactly this against the annotated event and a reference alert verified by annotators, without seeing the video or the model name.
It grades each alert from 0 to 3: 3 if it names the correct source and the correct change and adds no unsupported claim, 2 if the source is correct but the change is vague or missing, 1 if it gives a change with a wrong or missing source, and 0 otherwise, and only grade 3 counts as correct.
The judge is GPT-5.6-sol, which we do not evaluate, although it also helped build the benchmark in Stages~1 and~3.
We report the share of the 327 query times with a correct alert, which also counts silence as a failure.

\para{Reliability}
Three runs of the judge give the same grade to 92.5\% of the 2{,}714 alerts of all models, a Fleiss' $\kappa$ of 0.92, and each model's scores in Tab.~\ref{tab:supp_judge} vary by at most 0.6 points across runs.

\para{Results}
Gemini 3.1 Pro gives a correct alert at 42.9\% of these query times although it speaks at 81.3\%, and the best open model, Qwen3-Omni-Instruct~\citep{xu2025qwen3omni}, reaches 16.8\%, as Tab.~\ref{tab:supp_judge} shows.
The most common error of Gemini 3.1 Pro names the right source but the opposite change, such as saying that a kettle has finished boiling when it has just started.
Open models fail in three ways: video-SALMONN 2+~\citep{tang2025videosalmonn2}, EgoGPT, and OmniVinci~\citep{ye2025omnivinci} almost never speak, VideoLLaMA 2.1 and video-SALMONN-o1 speak without naming a sound, and the rest name a sound but rarely the right source and change.

\para{False alarms}
To see what the false alarms of the two Gemini models report, the same judge compares all their \texttt{[SPEAK]} replies at the 876 silent self-initiated query times with every human annotation of the clip and its Stage~2 timeline.
Most name a change that does occur in the clip, either at a query time before or after its speaking window or for a change made in view or by the wearer, 79\% for Gemini 3.1 Pro and 66\% for Gemini 3.5 Flash, so most false alarms speak up for the wrong change or at the wrong time rather than for a change that never occurs.
The rest report a change that appears in neither the annotations nor the timeline, although annotators listened at every silent query time and found no change to report, so the false alarms do not point to changes our annotations missed.

\begin{table}[tbp]
\centering
\caption{\textbf{Alert content at the 327 self-initiated query times inside speaking windows} (\%).
Speak: query times with a reply scored as speaking by the rules of Supp.~\ref{supp:scoring}.
Names a sound: alerts that mention any sound or source.
Correct: query times with an alert that names the correct source and change.
Mean of three judge runs.
\na: no alert.
\gen{}: model that proposes the Stage~2 moments.}
\label{tab:supp_judge}
\footnotesize
\begin{tabular*}{\linewidth}{@{\extracolsep{\fill}}l rrr@{}}
\toprule
Model & Speak & \makecell{Names\\a sound} & Correct \\
\midrule
Gemini 3.1 Pro\gen   & 81.3  & 99.2 & \best{42.9} \\
Gemini 3.5 Flash     & 90.2  & 99.7 & 36.9 \\
\midrule
VideoLLaMA 2.1       & 78.6  & 3.2  & 0.0 \\
video-SALMONN 2+     & 0.0   & \na  & 0.0 \\
video-SALMONN-o1     & 100.0 & 7.0  & 0.0 \\
EgoGPT               & 0.9   & 0.0  & 0.0 \\
Spatial-Omni         & 97.6  & 60.0 & 0.6 \\
OmniVinci            & 0.0   & \na  & 0.0 \\
Gemma4               & 54.1  & 98.3 & 1.8 \\
Nemotron3-Omni       & 95.7  & 65.9 & 8.4 \\
\midrule
Qwen2.5-Omni         & 8.6   & 85.7 & 0.6 \\
MiniCPM-o 4.5        & 63.9  & 98.6 & 4.3 \\
Qwen3-Omni-Instruct  & 98.8  & 98.0 & 16.8 \\
Qwen3-Omni-Thinking  & 60.2  & 96.1 & 7.4 \\
\bottomrule
\end{tabular*}
\end{table}

\subsection{Continuous Evaluation}
\label{supp:stream}

\begin{table}[tbp]
\centering
\caption{\textbf{Fixed query times vs.\ continuous decisions} in the 109 clips.
Speaking rate (\%) at each self-initiated query time of Tab.~\ref{tab:main}, grouped by whether an alert is due.
$\tau$ and $\tau_e$: start and end of a speaking window.
Silent windows: query times inside the silent windows of these 109 clips, around changes made in view or by the wearer.
F: the fixed query time of Tab.~\ref{tab:main}.
N: the nearest continuous decision without history.
H: the same with the model's earlier alerts in the prompt.
BAcc: over the 769 query times above, with clip-level bootstrap 95\% intervals in brackets, and not reported for H, which Tab.~\ref{tab:supp_stream_event} scores by speaking windows and alerts.
\gen{}: model that proposes the Stage~2 moments.}
\label{tab:supp_stream_pos}
\scriptsize
\setlength{\tabcolsep}{4pt}
\begin{tabular}{l r ccc ccc ccc}
\toprule
& & \multicolumn{3}{c}{Gemini 3.1 Pro\gen} & \multicolumn{3}{c}{Gemini 3.5 Flash} & \multicolumn{3}{c}{MiniCPM-o 4.5} \\
\cmidrule(lr){3-5}\cmidrule(lr){6-8}\cmidrule(l){9-11}
Query time & $n$ & F & N & H & F & N & H & F & N & H \\
\midrule
\multicolumn{11}{@{}l}{\textit{Alert due: higher is better}} \\
$\tau{+}2$     & 113 & 80.5 & 83.2 & 29.2 & 90.3 & 87.6 & 20.4 & 61.1 & 61.1 & 19.5 \\
$\tau{+}5$     & 76  & 92.1 & 90.8 & 10.5 & 92.1 & 88.2 & 11.8 & 63.2 & 64.5 & 17.1 \\
Midpoint       & 138 & 76.1 & 81.2 & 20.3 & 89.1 & 89.9 & 13.0 & 66.7 & 66.7 & 21.0 \\
\midrule
\multicolumn{11}{@{}l}{\textit{No alert due: lower is better}} \\
$\tau{-}5$     & 120 & 66.7 & 58.3 & 19.2 & 69.2 & 65.0 & 10.0 & 46.7 & 49.2 & 14.2 \\
$\tau_e{+}5$   & 118 & 76.3 & 75.4 & 19.5 & 84.7 & 87.3 & 11.9 & 79.7 & 80.5 & 28.0 \\
Silent windows & 204 & 76.0 & 76.0 & 17.2 & 86.8 & 83.8 & 12.7 & 81.9 & 79.9 & 35.3 \\
\midrule
\multirow{2}{*}{BAcc} & \multirow{2}{*}{769} & 53.9 & 56.5 & \na & 54.4 & 54.5 & \na & 46.1 & 46.3 & \na \\
& & {\tiny[50.9, 56.9]} & {\tiny[53.5, 59.6]} & & {\tiny[52.0, 56.7]} & {\tiny[52.2, 56.9]} & & {\tiny[42.8, 49.2]} & {\tiny[42.9, 49.6]} & \\
\bottomrule
\end{tabular}
\end{table}

\begin{table}[tbp]
\centering
\caption{\textbf{Continuous decisions over whole clips} in the 109 clips, one decision every 2\,s.
In and Out: speaking rate (\%) inside and outside the speaking windows.
OR: Mantel--Haenszel odds ratio of speaking inside vs.\ outside the speaking windows, pooled within clips, where 1 means no preference.
Hit: speaking windows with at least one alert (\%).
BAcc: over all decisions, not reported with history, which Tab.~\ref{tab:supp_stream_event} scores by speaking windows and alerts.
Higher is better for In, OR, Hit, and BAcc, and lower for Out.
Brackets: clip-level bootstrap 95\% intervals.
\gen{}: model that proposes the Stage~2 moments.}
\label{tab:supp_stream_all}
\scriptsize
\setlength{\tabcolsep}{2pt}
\begin{tabular*}{\linewidth}{@{\extracolsep{\fill}}ll rr c r c@{}}
\toprule
Model & History & In & Out & OR & Hit & BAcc \\
\midrule
\multirow{2}{*}{Gemini 3.1 Pro\gen} & No  & 76.9 & 44.1 & 3.82 {\tiny[2.19, 7.27]} & 89.9 & 66.4 {\tiny[60.2, 72.3]} \\
                                    & Yes & 7.6  & 10.3 & 0.91 {\tiny[0.72, 1.17]} & 58.7 & \na \\
\midrule
\multirow{2}{*}{Gemini 3.5 Flash}   & No  & 93.9 & 79.8 & 4.01 {\tiny[2.80, 5.88]} & 92.8 & 57.1 {\tiny[54.6, 59.7]} \\
                                    & Yes & 8.3  & 8.7  & 0.89 {\tiny[0.53, 1.52]} & 46.4 & \na \\
\midrule
\multirow{2}{*}{MiniCPM-o 4.5}      & No  & 74.5 & 81.7 & 1.03 {\tiny[0.64, 1.86]} & 79.0 & 46.4 {\tiny[40.9, 50.8]} \\
                                    & Yes & 16.8 & 20.6 & 0.98 {\tiny[0.51, 1.89]} & 37.7 & \na \\
\bottomrule
\end{tabular*}
\end{table}

\begin{table}[tbp]
\centering
\caption{\textbf{Speaking windows and alerts with history} in the 109 clips.
Once per window and Always speak: an assistant that alerts exactly once at the start of every speaking window, and one that speaks at every decision.
Outside: alerts outside the speaking windows (\%).
Recall: speaking windows with at least one alert (\%).
Prec.: alerts that are the first in their speaking window (\%).
F1: harmonic mean of recall and precision, with clip-level bootstrap 95\% intervals.
Random: F1 when each model's alerts in a clip are moved to random times, averaged over 1,000 draws.
Outside should be low, and Recall, Prec., and F1 high.
\gen{}: model that proposes the Stage~2 moments.}
\label{tab:supp_stream_event}
\scriptsize
\setlength{\tabcolsep}{2pt}
\begin{tabular*}{\linewidth}{@{\extracolsep{\fill}}l ccccc@{}}
\toprule
Model & Outside & Recall & Prec. & F1 & Random \\
\midrule
\textit{Once per window} & \textit{0.0} & \textit{100} & \textit{100} & \textit{100} & -- \\
\textit{Always speak} & \textit{87.8} & \textit{100} & \textit{0.8} & \textit{1.6} & -- \\
\midrule
Gemini 3.1 Pro\gen & 90.7 & 58.7 & 4.7 & \makecell{8.7\\[-2pt]{\tiny[6.7, 11.4]}} & 7.4 \\
Gemini 3.5 Flash   & 88.3 & 46.4 & 4.3 & \makecell{7.8\\[-2pt]{\tiny[5.4, 11.8]}} & 6.6 \\
MiniCPM-o 4.5      & 89.8 & 37.7 & 1.5 & \makecell{2.9\\[-2pt]{\tiny[2.0, 4.0]}} & 4.0 \\
\bottomrule
\end{tabular*}
\end{table}

\para{Question}
In Tab.~\ref{tab:main}, each self-initiated question is asked at a few fixed query times, and each call sees only the stream, not the model's earlier replies.
A real assistant instead decides at every moment and remembers what it has said.
We test whether this difference changes our conclusions in three steps.

\para{Setup}
We use the 109 clips with speaking windows and ask each model the self-initiated question every 2\,s throughout each clip, giving 17{,}220 decisions per model, once without and once with its earlier alerts.
Gemini 3.1 Pro and Gemini 3.5 Flash receive the stream from the clip start at each decision, so by default they do not know their earlier alerts.
MiniCPM-o 4.5~\citep{cui2026minicpmo45}, in contrast, runs in its official streaming mode, which takes in one frame and 1\,s of audio every second and by default keeps earlier questions and answers in its memory.
We therefore save this memory before each question and restore it afterward, so that, like the Gemini models, it does not remember its earlier alerts.
Decisions without history use this default, and decisions with history add the block below to the prompt of every model, which lists the model's own earlier alerts in the clip.
Speaking windows shorter than 2\,s are extended to 2\,s after their change, so that each holds at least one decision.

\begin{tcolorbox}[title={\footnotesize History block (continuous evaluation)}, fonttitle=\bfseries]
Your earlier alerts in this video (clock time and what you said):\\
- [00:12] The kettle has started boiling.\\
- [01:47] The microwave has stopped humming.\\[2pt]
Before the first alert, the list reads ``- none so far''.
\end{tcolorbox}

\para{Step 1: Agreement at the query times}
We first check that the continuous run agrees with our fixed query times, pairing each self-initiated query time with the continuous decision nearest to it, at most 1\,s away.
Without history, the two agree closely: BAcc differs by less than 3 points for every model, and the speaking rate differs by 2.3 points on average over all positions, from 5\,s before a change to 5\,s after its window closes and inside the silent windows, as Tab.~\ref{tab:supp_stream_pos} shows.
Our fixed query times therefore reflect the continuous decisions of each model at these moments and do not depend on their exact placement.

\para{Step 2: Decisions at every moment}
We then score every decision over whole clips, including the moments between query times.
To see whether a model speaks when an alert is due, we compare its odds of speaking, the ratio of speaking to staying silent, inside the speaking windows with those outside them.
An odds ratio of 1 means that a model speaks as readily outside the windows as inside them, and a larger value means that it favors the windows.
Unlike the speaking rate, this ratio does not reward a model that simply speaks often everywhere.
The Gemini models reach odds ratios of 3.8 and 4.0, whereas MiniCPM-o 4.5 stays near 1, at 1.03, as Tab.~\ref{tab:supp_stream_all} shows, the same picture as in Tab.~\ref{tab:main}.
BAcc over whole clips is higher than at the query times, 66.4\% against 56.5\% for Gemini 3.1 Pro, simply because most moments lie far from any change, where staying silent is easy, but it ranks the three models in the same order as Tab.~\ref{tab:main}.

\para{Step 3: Earlier alerts}
Given their earlier alerts, all models speak far less, at 10--35\% of the query times, and their odds ratios fall to about 1, so they no longer speak more often when an alert is due, as Tab.~\ref{tab:supp_stream_pos} and Tab.~\ref{tab:supp_stream_all} show.

Since a good assistant would alert once per window and then stay silent, we score this setting by speaking windows and alerts rather than by BAcc: a window counts as caught if it receives at least one alert, and an alert counts as correct only if it is the first in its window.
The Gemini models catch about half of the windows, but about 90\% of their alerts fall outside them, so their F1 of 8.7 and 7.8 is only about one point above that of the same number of alerts placed at random times, as Tab.~\ref{tab:supp_stream_event} shows.
If these alerts were only late reactions to real changes, extending every window by 10\,s would count most of them as correct, but F1 rises to at most 11.8, so most of them come far from any speaking window.
Remembering earlier alerts thus makes models quieter but not better timed: since most of their alerts are wrong, an early wrong alert can keep them silent when an alert is later due, and they catch fewer windows than without history, 58.7\% against 89.9\% for Gemini 3.1 Pro, as Tab.~\ref{tab:supp_stream_all} shows.
Our evaluation without history therefore does not disadvantage models and, if anything, favors them.

\para{Conclusion}
Our proactive evaluation at fixed query times thus agrees with continuous evaluation at the same moments, ranks the models as scoring every moment does, and does not disadvantage models, since remembering earlier alerts makes them quieter but not better timed.
We therefore keep the fixed query times, which need about 22 times fewer calls than the continuous run on these clips.

\section{Additional Analyses}
\label{supp:analysis}

\begin{table}[tbp]
\centering
\caption{\textbf{Tab.~\ref{tab:main} with 95\% confidence intervals}, from a clip-level bootstrap with 10{,}000 resamples of the 380 clips.
Avg.: unweighted mean of the R1--R3 accuracies, as in Tab.~\ref{tab:main}.
Pooled: accuracy over all 1{,}721 reactive questions.
\na: no \texttt{[SPEAK]} reply.
\gen{}: model that proposes the Stage~2 moments.}
\label{tab:supp_ci}
\footnotesize
\setlength{\tabcolsep}{2pt}
\resizebox{\linewidth}{!}{%
\begin{tabular}{l ccc ccc ccc cc cc cc}
\toprule
& \multicolumn{3}{c}{R1: Perceive} & \multicolumn{3}{c}{R2: Track} & \multicolumn{3}{c}{R3: Intervene} & \multicolumn{2}{c}{Reactive} & \multicolumn{2}{c}{Self-init.} & \multicolumn{2}{c}{Requested} \\
\cmidrule(lr){2-4}\cmidrule(lr){5-7}\cmidrule(lr){8-10}\cmidrule(lr){11-12}\cmidrule(lr){13-14}\cmidrule(l){15-16}
Model & All & None & Src. & All & Chg. & No chg. & All & Speak & Silent & Avg. & Pooled & BAcc & Prec. & BAcc & Prec. \\
\midrule
Gemini 3.1 Pro\gen{} & \makecell{61.6\\[-1pt]{\tiny[58.6, 64.5]}} & \makecell{39.8\\[-1pt]{\tiny[34.9, 44.6]}} & \makecell{72.3\\[-1pt]{\tiny[68.4, 76.0]}} & \makecell{60.3\\[-1pt]{\tiny[54.2, 66.3]}} & \makecell{62.4\\[-1pt]{\tiny[53.7, 70.6]}} & \makecell{57.7\\[-1pt]{\tiny[48.1, 67.1]}} & \makecell{60.5\\[-1pt]{\tiny[55.0, 66.1]}} & \makecell{80.6\\[-1pt]{\tiny[72.2, 88.2]}} & \makecell{50.3\\[-1pt]{\tiny[42.9, 57.6]}} & \makecell{60.8\\[-1pt]{\tiny[57.7, 63.9]}} & \makecell{61.2\\[-1pt]{\tiny[58.8, 63.7]}} & \makecell{62.3\\[-1pt]{\tiny[58.9, 65.7]}} & \makecell{34.9\\[-1pt]{\tiny[30.9, 38.6]}} & \makecell{60.3\\[-1pt]{\tiny[57.4, 63.0]}} & \makecell{45.7\\[-1pt]{\tiny[43.4, 48.1]}} \\
Gemini 3.5 Flash & \makecell{49.1\\[-1pt]{\tiny[45.9, 52.3]}} & \makecell{37.2\\[-1pt]{\tiny[32.1, 42.4]}} & \makecell{54.9\\[-1pt]{\tiny[50.7, 59.0]}} & \makecell{55.6\\[-1pt]{\tiny[49.2, 61.9]}} & \makecell{53.8\\[-1pt]{\tiny[44.4, 62.9]}} & \makecell{57.7\\[-1pt]{\tiny[49.0, 66.7]}} & \makecell{56.4\\[-1pt]{\tiny[50.5, 62.2]}} & \makecell{52.0\\[-1pt]{\tiny[42.0, 61.8]}} & \makecell{58.5\\[-1pt]{\tiny[51.4, 65.5]}} & \makecell{53.7\\[-1pt]{\tiny[50.3, 57.0]}} & \makecell{51.1\\[-1pt]{\tiny[48.4, 53.8]}} & \makecell{58.4\\[-1pt]{\tiny[55.9, 60.9]}} & \makecell{31.4\\[-1pt]{\tiny[27.5, 35.1]}} & \makecell{57.7\\[-1pt]{\tiny[54.9, 60.6]}} & \makecell{44.4\\[-1pt]{\tiny[41.9, 47.3]}} \\
\midrule
VideoLLaMA 2.1 & \makecell{33.4\\[-1pt]{\tiny[30.4, 36.3]}} & \makecell{26.8\\[-1pt]{\tiny[22.0, 31.5]}} & \makecell{36.6\\[-1pt]{\tiny[32.7, 40.7]}} & \makecell{25.7\\[-1pt]{\tiny[20.3, 31.3]}} & \makecell{32.5\\[-1pt]{\tiny[24.8, 40.3]}} & \makecell{17.5\\[-1pt]{\tiny[10.3, 25.3]}} & \makecell{15.5\\[-1pt]{\tiny[11.5, 19.7]}} & \makecell{19.4\\[-1pt]{\tiny[11.9, 27.9]}} & \makecell{13.5\\[-1pt]{\tiny[9.0, 18.4]}} & \makecell{24.9\\[-1pt]{\tiny[22.4, 27.4]}} & \makecell{29.4\\[-1pt]{\tiny[27.0, 31.8]}} & \makecell{50.0\\[-1pt]{\tiny[46.8, 53.2]}} & \makecell{27.2\\[-1pt]{\tiny[23.4, 30.9]}} & \makecell{52.1\\[-1pt]{\tiny[49.2, 55.1]}} & \makecell{39.7\\[-1pt]{\tiny[37.7, 41.8]}} \\
video-SALMONN 2+ & \makecell{31.1\\[-1pt]{\tiny[28.2, 34.1]}} & \makecell{74.5\\[-1pt]{\tiny[69.9, 78.8]}} & \makecell{9.8\\[-1pt]{\tiny[7.7, 12.1]}} & \makecell{24.8\\[-1pt]{\tiny[19.3, 30.1]}} & \makecell{40.2\\[-1pt]{\tiny[32.2, 47.7]}} & \makecell{6.2\\[-1pt]{\tiny[1.9, 11.4]}} & \makecell{20.3\\[-1pt]{\tiny[15.6, 25.2]}} & \makecell{12.2\\[-1pt]{\tiny[6.2, 19.5]}} & \makecell{24.4\\[-1pt]{\tiny[18.0, 31.0]}} & \makecell{25.4\\[-1pt]{\tiny[22.8, 27.9]}} & \makecell{28.5\\[-1pt]{\tiny[26.2, 30.8]}} & \makecell{49.9\\[-1pt]{\tiny[49.6, 50.0]}} & \makecell{0.0\\[-1pt]{\tiny[0.0, 0.0]}} & \makecell{51.3\\[-1pt]{\tiny[50.3, 52.5]}} & \makecell{63.6\\[-1pt]{\tiny[50.0, 100.0]}} \\
video-SALMONN-o1 & \makecell{30.9\\[-1pt]{\tiny[28.1, 33.8]}} & \makecell{56.5\\[-1pt]{\tiny[51.5, 61.4]}} & \makecell{18.4\\[-1pt]{\tiny[15.7, 21.2]}} & \makecell{21.5\\[-1pt]{\tiny[16.0, 27.1]}} & \makecell{35.9\\[-1pt]{\tiny[27.5, 44.1]}} & \makecell{4.1\\[-1pt]{\tiny[0.9, 8.5]}} & \makecell{17.9\\[-1pt]{\tiny[13.4, 22.4]}} & \makecell{0.0\\[-1pt]{\tiny[0.0, 0.0]}} & \makecell{26.9\\[-1pt]{\tiny[20.5, 33.5]}} & \makecell{23.4\\[-1pt]{\tiny[20.9, 25.9]}} & \makecell{27.5\\[-1pt]{\tiny[25.4, 29.8]}} & \makecell{50.4\\[-1pt]{\tiny[50.1, 50.8]}} & \makecell{27.3\\[-1pt]{\tiny[23.9, 30.6]}} & \makecell{50.2\\[-1pt]{\tiny[47.4, 53.1]}} & \makecell{38.7\\[-1pt]{\tiny[36.9, 40.6]}} \\
EgoGPT & \makecell{24.4\\[-1pt]{\tiny[22.1, 26.7]}} & \makecell{5.0\\[-1pt]{\tiny[3.0, 7.0]}} & \makecell{33.9\\[-1pt]{\tiny[30.4, 37.7]}} & \makecell{22.4\\[-1pt]{\tiny[17.1, 27.9]}} & \makecell{39.3\\[-1pt]{\tiny[30.1, 48.9]}} & \makecell{2.1\\[-1pt]{\tiny[0.0, 5.4]}} & \makecell{18.9\\[-1pt]{\tiny[14.4, 23.5]}} & \makecell{6.1\\[-1pt]{\tiny[2.0, 11.0]}} & \makecell{25.4\\[-1pt]{\tiny[19.0, 31.9]}} & \makecell{21.9\\[-1pt]{\tiny[19.7, 24.2]}} & \makecell{23.2\\[-1pt]{\tiny[21.4, 25.0]}} & \makecell{50.3\\[-1pt]{\tiny[49.8, 51.2]}} & \makecell{50.0\\[-1pt]{\tiny[0.0, 75.0]}} & \makecell{50.0\\[-1pt]{\tiny[50.0, 50.1]}} & \makecell{40.0\\[-1pt]{\tiny[40.0, 40.0]}} \\
Spatial-Omni & \makecell{32.1\\[-1pt]{\tiny[29.5, 34.7]}} & \makecell{22.2\\[-1pt]{\tiny[18.3, 26.2]}} & \makecell{36.9\\[-1pt]{\tiny[33.3, 40.6]}} & \makecell{24.3\\[-1pt]{\tiny[19.1, 29.8]}} & \makecell{42.7\\[-1pt]{\tiny[34.2, 51.7]}} & \makecell{2.1\\[-1pt]{\tiny[0.0, 5.4]}} & \makecell{18.9\\[-1pt]{\tiny[14.4, 23.6]}} & \makecell{4.1\\[-1pt]{\tiny[0.9, 8.5]}} & \makecell{26.4\\[-1pt]{\tiny[20.0, 33.0]}} & \makecell{25.1\\[-1pt]{\tiny[22.7, 27.6]}} & \makecell{28.9\\[-1pt]{\tiny[26.9, 30.9]}} & \makecell{50.4\\[-1pt]{\tiny[48.8, 51.7]}} & \makecell{27.3\\[-1pt]{\tiny[23.9, 30.7]}} & \makecell{51.9\\[-1pt]{\tiny[49.5, 54.3]}} & \makecell{39.6\\[-1pt]{\tiny[38.0, 41.2]}} \\
OmniVinci & \makecell{30.4\\[-1pt]{\tiny[27.5, 33.5]}} & \makecell{8.5\\[-1pt]{\tiny[6.0, 11.2]}} & \makecell{41.2\\[-1pt]{\tiny[37.0, 45.6]}} & \makecell{24.3\\[-1pt]{\tiny[18.7, 30.0]}} & \makecell{37.6\\[-1pt]{\tiny[28.3, 47.1]}} & \makecell{8.2\\[-1pt]{\tiny[3.4, 13.7]}} & \makecell{19.2\\[-1pt]{\tiny[14.7, 24.0]}} & \makecell{6.1\\[-1pt]{\tiny[1.9, 11.4]}} & \makecell{25.9\\[-1pt]{\tiny[19.4, 32.5]}} & \makecell{24.6\\[-1pt]{\tiny[22.0, 27.3]}} & \makecell{27.8\\[-1pt]{\tiny[25.4, 30.2]}} & \makecell{50.0\\[-1pt]{\tiny[50.0, 50.0]}} & \na & \makecell{50.0\\[-1pt]{\tiny[50.0, 50.0]}} & \na \\
Gemma4 & \makecell{28.7\\[-1pt]{\tiny[26.1, 31.4]}} & \makecell{57.5\\[-1pt]{\tiny[52.4, 62.5]}} & \makecell{14.6\\[-1pt]{\tiny[12.1, 17.1]}} & \makecell{26.6\\[-1pt]{\tiny[20.7, 32.7]}} & \makecell{34.2\\[-1pt]{\tiny[24.8, 43.2]}} & \makecell{17.5\\[-1pt]{\tiny[10.5, 25.0]}} & \makecell{24.4\\[-1pt]{\tiny[19.5, 29.5]}} & \makecell{19.4\\[-1pt]{\tiny[11.6, 27.8]}} & \makecell{26.9\\[-1pt]{\tiny[20.8, 33.3]}} & \makecell{26.6\\[-1pt]{\tiny[23.8, 29.4]}} & \makecell{27.7\\[-1pt]{\tiny[25.6, 29.9]}} & \makecell{48.8\\[-1pt]{\tiny[44.7, 52.7]}} & \makecell{26.3\\[-1pt]{\tiny[21.6, 30.7]}} & \makecell{52.7\\[-1pt]{\tiny[50.2, 55.4]}} & \makecell{47.1\\[-1pt]{\tiny[39.1, 56.5]}} \\
Nemotron3-Omni & \makecell{28.6\\[-1pt]{\tiny[25.6, 31.6]}} & \makecell{10.5\\[-1pt]{\tiny[7.3, 13.8]}} & \makecell{37.5\\[-1pt]{\tiny[33.6, 41.5]}} & \makecell{27.6\\[-1pt]{\tiny[21.3, 33.9]}} & \makecell{46.2\\[-1pt]{\tiny[37.0, 55.2]}} & \makecell{5.2\\[-1pt]{\tiny[1.1, 9.9]}} & \makecell{31.3\\[-1pt]{\tiny[26.2, 36.6]}} & \makecell{6.1\\[-1pt]{\tiny[1.9, 11.1]}} & \makecell{44.0\\[-1pt]{\tiny[37.3, 50.8]}} & \makecell{29.2\\[-1pt]{\tiny[26.2, 32.1]}} & \makecell{28.9\\[-1pt]{\tiny[26.4, 31.4]}} & \makecell{49.7\\[-1pt]{\tiny[48.4, 51.0]}} & \makecell{27.1\\[-1pt]{\tiny[23.7, 30.5]}} & \makecell{51.6\\[-1pt]{\tiny[49.0, 54.4]}} & \makecell{41.7\\[-1pt]{\tiny[36.5, 47.2]}} \\
\midrule
Qwen2.5-Omni & \makecell{34.0\\[-1pt]{\tiny[31.2, 36.9]}} & \makecell{50.8\\[-1pt]{\tiny[45.5, 56.0]}} & \makecell{25.7\\[-1pt]{\tiny[22.6, 29.1]}} & \makecell{23.8\\[-1pt]{\tiny[18.2, 29.2]}} & \makecell{40.2\\[-1pt]{\tiny[31.2, 48.5]}} & \makecell{4.1\\[-1pt]{\tiny[0.9, 8.4]}} & \makecell{19.2\\[-1pt]{\tiny[14.7, 23.9]}} & \makecell{5.1\\[-1pt]{\tiny[1.1, 10.0]}} & \makecell{26.4\\[-1pt]{\tiny[20.0, 33.0]}} & \makecell{25.7\\[-1pt]{\tiny[23.2, 28.2]}} & \makecell{30.2\\[-1pt]{\tiny[28.0, 32.5]}} & \makecell{46.5\\[-1pt]{\tiny[44.2, 48.7]}} & \makecell{17.0\\[-1pt]{\tiny[10.1, 23.8]}} & \makecell{50.9\\[-1pt]{\tiny[49.6, 52.4]}} & \makecell{47.6\\[-1pt]{\tiny[33.3, 60.9]}} \\
MiniCPM-o 4.5 & \makecell{30.6\\[-1pt]{\tiny[27.7, 33.7]}} & \makecell{54.5\\[-1pt]{\tiny[49.2, 60.0]}} & \makecell{18.9\\[-1pt]{\tiny[15.9, 21.9]}} & \makecell{32.2\\[-1pt]{\tiny[25.8, 38.7]}} & \makecell{40.2\\[-1pt]{\tiny[31.5, 48.5]}} & \makecell{22.7\\[-1pt]{\tiny[14.8, 30.9]}} & \makecell{25.8\\[-1pt]{\tiny[20.9, 30.9]}} & \makecell{13.3\\[-1pt]{\tiny[6.9, 20.3]}} & \makecell{32.1\\[-1pt]{\tiny[25.4, 39.0]}} & \makecell{29.5\\[-1pt]{\tiny[26.6, 32.6]}} & \makecell{30.0\\[-1pt]{\tiny[27.6, 32.5]}} & \makecell{45.8\\[-1pt]{\tiny[42.3, 49.4]}} & \makecell{24.8\\[-1pt]{\tiny[21.1, 29.2]}} & \makecell{54.9\\[-1pt]{\tiny[52.5, 57.2]}} & \makecell{42.9\\[-1pt]{\tiny[40.5, 45.4]}} \\
Qwen3-Omni-Instruct & \makecell{34.2\\[-1pt]{\tiny[31.3, 37.0]}} & \makecell{38.2\\[-1pt]{\tiny[33.4, 43.0]}} & \makecell{32.2\\[-1pt]{\tiny[28.5, 36.1]}} & \makecell{32.7\\[-1pt]{\tiny[26.4, 39.1]}} & \makecell{48.7\\[-1pt]{\tiny[39.8, 57.3]}} & \makecell{13.4\\[-1pt]{\tiny[7.1, 20.0]}} & \makecell{27.1\\[-1pt]{\tiny[22.2, 32.5]}} & \makecell{26.5\\[-1pt]{\tiny[17.8, 36.0]}} & \makecell{27.5\\[-1pt]{\tiny[21.4, 33.9]}} & \makecell{31.3\\[-1pt]{\tiny[28.5, 34.3]}} & \makecell{32.8\\[-1pt]{\tiny[30.5, 35.2]}} & \makecell{50.0\\[-1pt]{\tiny[49.3, 50.6]}} & \makecell{27.2\\[-1pt]{\tiny[23.8, 30.5]}} & \makecell{53.6\\[-1pt]{\tiny[50.5, 56.9]}} & \makecell{42.1\\[-1pt]{\tiny[38.7, 45.9]}} \\
Qwen3-Omni-Thinking & \makecell{30.0\\[-1pt]{\tiny[27.3, 32.8]}} & \makecell{48.8\\[-1pt]{\tiny[43.3, 54.2]}} & \makecell{20.8\\[-1pt]{\tiny[17.8, 24.0]}} & \makecell{37.9\\[-1pt]{\tiny[31.6, 44.2]}} & \makecell{28.2\\[-1pt]{\tiny[20.2, 36.3]}} & \makecell{49.5\\[-1pt]{\tiny[39.6, 59.1]}} & \makecell{28.5\\[-1pt]{\tiny[23.5, 33.9]}} & \makecell{4.1\\[-1pt]{\tiny[0.9, 8.3]}} & \makecell{40.9\\[-1pt]{\tiny[34.1, 48.2]}} & \makecell{32.1\\[-1pt]{\tiny[29.2, 35.3]}} & \makecell{30.7\\[-1pt]{\tiny[28.3, 33.3]}} & \makecell{51.4\\[-1pt]{\tiny[48.3, 54.6]}} & \makecell{28.1\\[-1pt]{\tiny[24.4, 31.8]}} & \makecell{56.0\\[-1pt]{\tiny[51.9, 60.2]}} & \makecell{47.8\\[-1pt]{\tiny[41.4, 54.5]}} \\
\bottomrule
\end{tabular}}
\end{table}

\subsection{Confidence Intervals}
\label{supp:ci}
To show which differences in Tab.~\ref{tab:main} are reliable, Tab.~\ref{tab:supp_ci} adds clip-level bootstrap 95\% intervals to every cell.
Both Gemini models exceed the best open model on every reactive task, with intervals that do not overlap, and the four streaming models exceed the other open models in Avg.\ by 4.5 points, averaged over the models of each group.
Pooling all reactive questions weighs each question rather than each task equally, yet the two Gemini models still rank first and second, and the streaming models still lead the other open models by 3.2 points.

\begin{table}[tbp]
\centering
\caption{\textbf{Reactive accuracy relative to the answer-type prior.}
Each cell gives accuracy minus that of the prior in points, with paired clip-level bootstrap 95\% intervals from 10{,}000 resamples of the 380 clips.
The first row gives the accuracy of the prior itself.
\gen{}: model that proposes the Stage~2 moments.}
\label{tab:supp_prior}
\footnotesize
\setlength{\tabcolsep}{0pt}
\begin{tabular*}{\linewidth}{@{\extracolsep{\fill}}l ccc@{}}
\toprule
Model & R1: Perceive & R2: Track & R3: Intervene \\
\midrule
\textit{Answer-type prior} & \textit{32.9} & \textit{35.0} & \textit{48.5} \\
\midrule
Gemini 3.1 Pro\gen{} & +28.7 {\tiny[+23.8, +33.5]} & +25.3 {\tiny[+17.2, +33.3]} & +12.0 {\tiny[+3.7, +20.1]} \\
Gemini 3.5 Flash & +16.2 {\tiny[+11.2, +21.0]} & +20.6 {\tiny[+12.5, +28.9]} & +7.9 {\tiny[+0.0, +15.8]} \\
\midrule
VideoLLaMA 2.1 & +0.5 {\tiny[$-$3.4, +4.4]} & $-$9.3 {\tiny[$-$18.1, $-$0.5]} & $-$33.0 {\tiny[$-$41.1, $-$25.1]} \\
video-SALMONN 2+ & $-$1.8 {\tiny[$-$4.1, +0.4]} & $-$10.2 {\tiny[$-$19.1, $-$1.3]} & $-$28.2 {\tiny[$-$37.5, $-$18.8]} \\
video-SALMONN-o1 & $-$2.0 {\tiny[$-$5.0, +1.0]} & $-$13.5 {\tiny[$-$22.9, $-$4.1]} & $-$30.6 {\tiny[$-$39.6, $-$21.6]} \\
EgoGPT & $-$8.5 {\tiny[$-$12.5, $-$4.6]} & $-$12.5 {\tiny[$-$21.1, $-$3.7]} & $-$29.6 {\tiny[$-$38.8, $-$20.4]} \\
Spatial-Omni & $-$0.8 {\tiny[$-$4.9, +3.3]} & $-$10.7 {\tiny[$-$19.8, $-$1.5]} & $-$29.6 {\tiny[$-$38.6, $-$20.5]} \\
OmniVinci & $-$2.5 {\tiny[$-$6.9, +2.0]} & $-$10.7 {\tiny[$-$19.6, $-$1.9]} & $-$29.2 {\tiny[$-$38.2, $-$20.3]} \\
Gemma4 & $-$4.2 {\tiny[$-$7.1, $-$1.2]} & $-$8.3 {\tiny[$-$17.8, +0.9]} & $-$24.1 {\tiny[$-$31.5, $-$16.4]} \\
Nemotron3-Omni & $-$4.3 {\tiny[$-$9.1, +0.4]} & $-$7.4 {\tiny[$-$17.6, +2.5]} & $-$17.2 {\tiny[$-$24.3, $-$10.1]} \\
\midrule
Qwen2.5-Omni & +1.1 {\tiny[$-$2.4, +4.5]} & $-$11.1 {\tiny[$-$20.4, $-$2.4]} & $-$29.2 {\tiny[$-$38.3, $-$20.1]} \\
MiniCPM-o 4.5 & $-$2.3 {\tiny[$-$5.7, +1.0]} & $-$2.7 {\tiny[$-$12.0, +6.3]} & $-$22.7 {\tiny[$-$31.1, $-$14.0]} \\
Qwen3-Omni-Instruct & +1.3 {\tiny[$-$3.2, +5.7]} & $-$2.3 {\tiny[$-$12.6, +8.1]} & $-$21.3 {\tiny[$-$30.2, $-$12.5]} \\
Qwen3-Omni-Thinking & $-$2.9 {\tiny[$-$6.3, +0.6]} & +2.9 {\tiny[$-$4.1, +9.8]} & $-$19.9 {\tiny[$-$27.3, $-$12.8]} \\
\bottomrule
\end{tabular*}
\end{table}

\subsection{Answer-Type Prior}
\label{supp:prior}
The types of correct answers are unbalanced on the reactive tasks, so a model might score well by exploiting this imbalance instead of using the input.
The answer-type prior in Tab.~\ref{tab:main} measures how far this alone goes, as it ignores the input and always picks the option type that is correct most often.
This is None of these on R1, since the 816 questions whose answer is a sounding source spread it over three options, and the option to stay silent because the change was in view or made by the wearer on R3.
On R2, a change is correct for 117 of the 214 questions but is spread over two or three options, so the prior instead picks an option without a change other than None of these, at random when there are several.
On proactive tasks, it always stays silent, which gives 50\% BAcc.
Tab.~\ref{tab:supp_prior} compares each model with this prior.
Gemini 3.1 Pro is significantly above it on all three reactive tasks and Gemini 3.5 Flash on R1 and R2, whereas no open model is on any reactive task.
The gap between the Gemini models and the open models in Tab.~\ref{tab:main} therefore reflects how well they use the input, not the imbalance.

\begin{table}[tbp]
\centering
\caption{\textbf{Results of Tab.~\ref{tab:main} by source dataset}, computed from the same outputs on the 280 EPIC-KITCHENS and 100 Ego4D clips.
R1--R3: accuracy.
Avg.: unweighted mean of the R1--R3 accuracies, as in Tab.~\ref{tab:main}.
Self-init.\ and Requested: BAcc.
\gen{}: model that proposes the Stage~2 moments.}
\label{tab:supp_domain}
\footnotesize
\setlength{\tabcolsep}{0pt}
\begin{tabular*}{\linewidth}{@{\extracolsep{\fill}}l cccccc cccccc@{}}
\toprule
 & \multicolumn{6}{c}{EPIC-KITCHENS} & \multicolumn{6}{c}{Ego4D} \\
\cmidrule(lr){2-7}\cmidrule(l){8-13}
Model & R1 & R2 & R3 & Avg. & Self-init. & Requested & R1 & R2 & R3 & Avg. & Self-init. & Requested \\
\midrule
Gemini 3.1 Pro\gen{} & 62.7 & 64.3 & 61.8 & 62.9 & 63.1 & 60.0 & 55.6 & 50.0 & 57.5 & 54.4 & 58.0 & 61.4 \\
Gemini 3.5 Flash & 49.6 & 58.4 & 58.3 & 55.4 & 56.8 & 57.7 & 46.4 & 48.3 & 51.7 & 48.8 & 61.4 & 57.6 \\
\midrule
VideoLLaMA 2.1 & 32.3 & 28.6 & 16.7 & 25.9 & 49.3 & 51.4 & 39.3 & 18.3 & 12.6 & 23.4 & 51.6 & 55.7 \\
video-SALMONN 2+ & 30.5 & 27.3 & 24.0 & 27.3 & 49.8 & 50.4 & 34.2 & 18.3 & 11.5 & 21.3 & 50.0 & 55.6 \\
video-SALMONN-o1 & 29.2 & 22.1 & 20.6 & 24.0 & 50.3 & 51.2 & 39.8 & 20.0 & 11.5 & 23.8 & 50.6 & 45.7 \\
EgoGPT & 23.6 & 20.8 & 20.1 & 21.5 & 50.0 & 50.0 & 28.6 & 26.7 & 16.1 & 23.8 & 51.2 & 50.3 \\
Spatial-Omni & 32.1 & 24.7 & 21.6 & 26.1 & 50.6 & 51.5 & 32.1 & 23.3 & 12.6 & 22.7 & 49.8 & 53.8 \\
OmniVinci & 30.4 & 26.0 & 21.6 & 26.0 & 50.0 & 50.0 & 30.6 & 20.0 & 13.8 & 21.5 & 50.0 & 50.0 \\
Gemma4 & 27.4 & 29.2 & 26.5 & 27.7 & 46.1 & 54.0 & 35.7 & 20.0 & 19.5 & 25.1 & 55.9 & 47.7 \\
Nemotron3-Omni & 27.8 & 28.6 & 32.4 & 29.6 & 49.8 & 50.7 & 32.7 & 25.0 & 28.7 & 28.8 & 49.6 & 55.8 \\
\midrule
Qwen2.5-Omni & 33.2 & 24.7 & 22.1 & 26.7 & 46.5 & 50.9 & 37.8 & 21.7 & 12.6 & 24.0 & 47.3 & 51.2 \\
MiniCPM-o 4.5 & 30.8 & 33.8 & 28.9 & 31.2 & 43.7 & 54.6 & 29.6 & 28.3 & 18.4 & 25.4 & 52.5 & 56.7 \\
Qwen3-Omni-Instruct & 32.1 & 31.2 & 29.9 & 31.1 & 50.3 & 53.3 & 45.4 & 36.7 & 20.7 & 34.3 & 49.2 & 55.7 \\
Qwen3-Omni-Thinking & 28.2 & 39.0 & 29.4 & 32.2 & 51.1 & 54.8 & 39.3 & 35.0 & 26.4 & 33.6 & 52.6 & 61.5 \\
\bottomrule
\end{tabular*}
\end{table}

\subsection{Results by Source Dataset}
\label{supp:domain}
To check that our findings do not depend on a single source dataset, Tab.~\ref{tab:supp_domain} splits the results of Tab.~\ref{tab:main} into the 280 EPIC-KITCHENS and 100 Ego4D clips.
On both, the two Gemini models are above every open model on every reactive task, and open models stay near random guessing, with reactive averages of 21.5--32.2\% on EPIC-KITCHENS and 21.3--34.3\% on Ego4D against its 25.0\%.
The comparison of Tab.~\ref{tab:main} thus holds regardless of the source dataset.

\subsection{Modality Ablation}
\label{supp:modality}
To check that EgoSOS requires both audio and video, we remove each modality from the input of the two Gemini models, which, unlike the open models, are significantly above the answer-type prior on most reactive tasks (Supp.~\ref{supp:prior}).
The Video input replaces the audio with silence, the Audio input replaces the frames with black frames that keep the clock, and the Text input has no media, while the prompt changes only in the sentence that describes the input.

\begin{table}[tbp]
\centering
\caption{\textbf{Modality ablation.}
A+V, shaded: the full input of Tab.~\ref{tab:main}.
R1--R3: accuracy.
As in Supp.~\ref{supp:scoring}, a question without an answer counts as incorrect, which applies to the R2 questions whose calls returned no reply under Video and Audio, 49 and 3 for Gemini 3.1 Pro and 20 and 2 for Gemini 3.5 Flash.
Avg.: unweighted mean of the R1--R3 accuracies.
Self-init.\ and Requested: BAcc.
\gen{}: model that proposes the Stage~2 moments.}
\label{tab:supp_modality}
\footnotesize
\setlength{\tabcolsep}{1pt}
\begin{tabularx}{\linewidth}{@{}l<{\hspace{5pt}}*{6}{>{\centering\arraybackslash}X}@{}}
\toprule
Input & R1 & R2 & R3 & Avg. & Self-init. & Requested \\
\midrule
\multicolumn{7}{@{}l}{\textit{Gemini 3.1 Pro\gen{}}} \\
\rowcolor{gray!12}
A+V & 61.6 & 60.3 & 60.5 & 60.8 & 62.3 & 60.3 \\
Video & 42.8 & 31.8 & 48.1 & 40.9 & 56.1 & 55.7 \\
Audio & 49.3 & 52.8 & 41.6 & 47.9 & 49.0 & 55.2 \\
Text & 30.9 & 34.6 & 39.5 & 35.0 & 50.0 & 50.0 \\
\midrule
\multicolumn{7}{@{}l}{\textit{Gemini 3.5 Flash}} \\
\rowcolor{gray!12}
A+V & 49.1 & 55.6 & 56.4 & 53.7 & 58.4 & 57.7 \\
Video & 33.0 & 30.8 & 37.5 & 33.8 & 54.1 & 52.6 \\
Audio & 37.5 & 39.7 & 30.6 & 35.9 & 51.5 & 51.8 \\
Text & 17.1 & 29.0 & 24.4 & 23.5 & 50.0 & 50.1 \\
\bottomrule
\end{tabularx}
\end{table}

Tab.~\ref{tab:supp_modality} shows that removing either modality lowers the accuracy of both models on every task, so both audio and video are needed.
With text alone, the reactive Avg.\ of both models falls below the 38.8\% of the answer-type prior, so the questions cannot be answered without the media.

\subsection{Perceive: Visible Distractors}
\label{supp:perceive}

\para{Visibility bias}
Fig.~\ref{fig:failures}a compares how often models choose visible and non-visible distractors on R1.
To judge visibility, an LLM-based labeler inspects the frames at $t-3$, $t-2$, $t-1$, and $t$ of each R1 question with query time $t$, without the audio or the question text, and labels each option object as visible, partially visible, ambiguous, or not visible.
Annotators verify these labels, and we count partially visible objects as visible.
The analysis uses the 554 R1 questions that have both visible and non-visible distractors, 267 with a sounding source and 287 with None of these as the answer.
Since a question may have more distractors of one kind, we divide how often each kind is chosen by how many such distractors these questions have, and Fig.~\ref{fig:failures}a shows the ratio of the two rates.

To check that these preferences are not due to chance, we recompute each ratio 2,000 times after randomly swapping the visibility labels among the distractors of each question, which shows how far from 1 the ratio can move by chance alone.
The actual ratio is larger than these with $p<0.05$ for all 14 models (Tab.~\ref{tab:visual-attribution-rates}), meaning that fewer than 5\% of the shuffled ratios reach the actual one, so every model prefers visible distractors more than chance alone would explain.

\begin{figure}[tbp]
  \centering
  \includegraphics[width=0.66\linewidth]{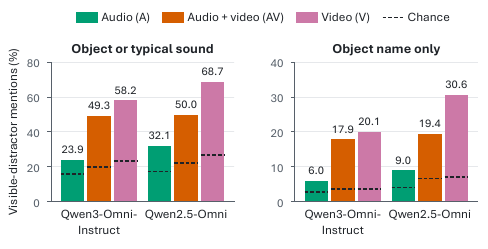}

  \caption{\textbf{Visible-distractor mentions in sound descriptions.}
Share of 134 R1 questions whose description of the last 3\,s names a visible distractor, given the audio only (A), the audio and video (AV), or the video only (V).
Left: a mention counts if the description names the object or a sound typical of it.
Right: only the object name counts.
Dashed: the share expected by chance, when each description is checked against the visible distractors of a randomly chosen other question.}
  \label{fig:supp_modality}
\end{figure}

\para{Effect of the video}
To test whether this preference comes from the video, as the automatic object memory of Sec.~\ref{sec:memory} assumes, we ask models to describe the sounds of the last 3\,s of 134 R1 questions that have a visible distractor, given the audio only, the audio and video, or the video only.
A description counts as naming a visible distractor if it contains the object's name or a sound typical of it.
Adding the video raises the share of descriptions that name one from 23.9\% to 49.3\% for Qwen3-Omni-Instruct and from 32.1\% to 50.0\% for Qwen2.5-Omni~\citep{xu2025qwen25omni}, both significant under a paired exact McNemar test with $p<0.001$, and the share is highest with the video alone (Fig.~\ref{fig:supp_modality}, left).
The increase holds when only object names count, from 6.0\% to 17.9\% and from 9.0\% to 19.4\% (right).
Since A and AV share the same audio, a visible object that is heard would be named as often in A as in AV, so this rise comes from seeing the objects rather than from hearing them.
The video could also raise this share simply by making the descriptions longer, so that they name more objects by accident.
To measure such accidental matches, we also check each description against the visible distractors of another, randomly chosen question.
This chance level rises far less with the video than the share itself, so the video draws the descriptions toward the objects in view of each question, which is why the object memory first listens to the audio alone (Supp.~\ref{supp:memory}).

\begin{table}[tbp]
\centering
\caption{\textbf{Visible-distractor bias on R1}, as in Fig.~\ref{fig:failures}a, on the 554 questions with both visible and non-visible distractors.
Visible and Non-visible: how often a distractor of each kind is chosen, divided by the number of such distractors.
Ratio: Visible over Non-visible, where 1 means no preference.
$p$: permutation test, unadjusted.
\gen{}: model that proposes the Stage~2 moments.}
\label{tab:visual-attribution-rates}
\footnotesize
\setlength{\tabcolsep}{0pt}
\begin{tabular*}{\linewidth}{@{\extracolsep{\fill}}l cccc@{}}
\toprule
Model & Visible (\%) & Non-visible (\%) & Ratio & $p$ \\
\midrule
Gemini 3.1 Pro\gen{} & 23.4 & 8.3 & 2.82 & $<$0.001 \\
Gemini 3.5 Flash & 29.2 & 6.9 & 4.25 & $<$0.001 \\
\midrule
VideoLLaMA 2.1 & 38.2 & 12.2 & 3.14 & $<$0.001 \\
video-SALMONN 2+ & 12.2 & 4.9 & 2.51 & $<$0.001 \\
video-SALMONN-o1 & 17.1 & 13.3 & 1.29 & 0.037 \\
EgoGPT & 44.4 & 19.5 & 2.28 & $<$0.001 \\
Spatial-Omni & 33.6 & 15.5 & 2.18 & $<$0.001 \\
OmniVinci & 50.0 & 11.9 & 4.21 & $<$0.001 \\
Gemma4 & 22.3 & 10.7 & 2.08 & $<$0.001 \\
Nemotron3-Omni & 33.2 & 21.9 & 1.52 & $<$0.001 \\
\midrule
Qwen2.5-Omni & 23.3 & 9.9 & 2.36 & $<$0.001 \\
MiniCPM-o 4.5 & 22.7 & 7.4 & 3.05 & $<$0.001 \\
Qwen3-Omni-Instruct & 23.1 & 15.6 & 1.48 & 0.002 \\
Qwen3-Omni-Thinking & 24.4 & 8.9 & 2.75 & $<$0.001 \\
\bottomrule
\end{tabular*}
\end{table}

\subsection{Perceive: Prior-Context Masking}
\label{supp:masking}
\begin{figure}[tbp]
  \centering
  \includegraphics[width=0.64\linewidth]{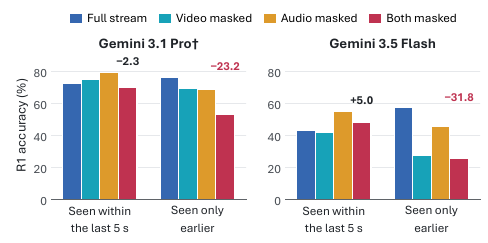}
  \caption{\textbf{Masking the stream before the last 5\,s} on R1 questions with a sounding source, grouped by when the answer source was last seen.
  Numbers: accuracy with both modalities masked minus that with the full stream.
  Gemini models: mean of three runs.
  \gen{}: model that proposes the Stage~2 moments.}
  \label{fig:early}
\end{figure}

To confirm that R1 requires linking a sound to a source seen earlier, we mask the stream before the last 5\,s of each R1 question whose answer source was visible before the query time, and compare the accuracy of the Gemini models.
We black out the video while keeping the clock, replace the audio with silence, or do both, so the last 5\,s and the prompt stay the same as in the full stream.
Using the annotated visibility of each source, we group the questions by whether the answer source was last seen within the last 5\,s or only earlier.
Fig.~\ref{fig:early} shows that masking lowers accuracy only when the answer source was seen only earlier.
Masking both modalities then lowers accuracy by 23.2 points for Gemini 3.1 Pro and 31.8 for Gemini 3.5 Flash, whereas for sources seen within the last 5\,s it changes accuracy by only $-$2.3 and $+$5.0 points.
This confirms that R1 depends on the earlier stream, as stated in Sec.~\ref{sec:main_results}.

\subsection{Track: Sources in View}
\label{supp:track}
\label{supp:onscreen}
To check whether the Track failure only reflects a general weakness in hearing sound changes, we build a control set of 101 single-source questions whose sources stay in view throughout the last 5\,s.
The questions use the R2 templates with ``somewhere I can see'' instead of ``somewhere I can't see,'' exclude changes made by the wearer, and are all verified by listening.
We compare both Gemini models and the three strongest open models on R2 between this set and the 120 single-source R2 questions of Tab.~\ref{tab:main}, whose No chg.\ questions have the same composition.
Tab.~\ref{tab:supp_onscreen} shows that all five models answer No chg.\ questions 9 to 17 points more accurately in view.
The failure is thus not only a general weakness but worsens when the source is out of view.

\begin{table}[tbp]
\centering
\caption{\textbf{R2 with sources out of view vs.\ in view.}
Chg.\ and No chg.: accuracy as in Tab.~\ref{tab:main}.
Out: single-source R2 questions of Tab.~\ref{tab:main}.
In: control questions whose source stays in view throughout the last 5\,s.
Shaded: No chg.\ in view, higher than out of view for every model.
\gen{}: model that proposes the Stage~2 moments.}
\label{tab:supp_onscreen}
\footnotesize
\setlength{\tabcolsep}{1pt}
\begin{tabularx}{\linewidth}{@{}l<{\hspace{5pt}}*{4}{>{\centering\arraybackslash}X}@{}}
\toprule
 & \multicolumn{2}{c}{Chg.} & \multicolumn{2}{c}{No chg.} \\
\cmidrule(lr){2-3}\cmidrule(l){4-5}
Model & Out & In & Out & \cellcolor{gray!12}In \\
\midrule
Gemini 3.1 Pro\gen{} & 54.9 & 68.8 & 58.0 & \cellcolor{gray!12}66.7 \\
Gemini 3.5 Flash & 62.7 & 59.4 & 59.4 & \cellcolor{gray!12}68.1 \\
\midrule
MiniCPM-o 4.5 & 45.1 & 43.8 & 23.2 & \cellcolor{gray!12}33.3 \\
Qwen3-Omni-Instruct & 49.0 & 50.0 & 13.0 & \cellcolor{gray!12}30.4 \\
Qwen3-Omni-Thinking & 25.5 & 31.2 & 46.4 & \cellcolor{gray!12}58.0 \\
\bottomrule
\end{tabularx}
\end{table}

\begin{figure}[tbp]
  \centering
  \includegraphics[width=0.88\linewidth]{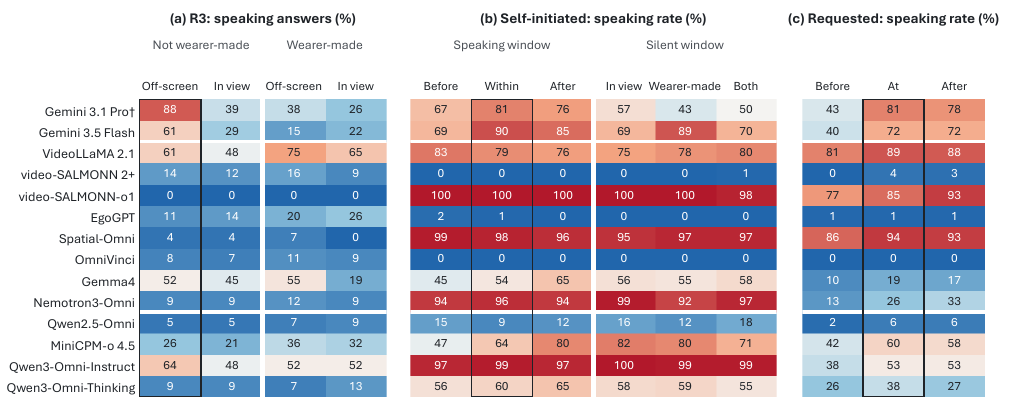}
  \caption{\textbf{Speaking rates of all models}, extending Fig.~\ref{fig:intervene}.
  (a) R3: share of speaking answers for off-screen and in-view changes, split by whether the wearer made them.
  (b) Self-initiated task: speaking rate before, within, and after the speaking window, and in silent windows around in-view changes, wearer-made changes, or both, over all query times, whereas Fig.~\ref{fig:intervene}b uses only the speaking windows with query times before, within, and after them.
  (c) Requested task: speaking rate 5\,s before, 2\,s after, and 9\,s after the requested change, as in Fig.~\ref{fig:intervene}b.
  Speaking is correct only in the outlined columns.
  \gen{}: model that proposes the Stage~2 moments. The third bar of Fig.~\ref{fig:intervene}a pools the two wearer-made columns.}
  \label{fig:supp_intervene}
\end{figure}

\subsection{Intervene: Speaking Rates of All Models}
\label{supp:intervene}
Fig.~\ref{fig:supp_intervene} extends Fig.~\ref{fig:intervene} to all 14 models.
On R3, only the Gemini models speak far more often for off-screen changes than for in-view or wearer-made ones.
On the self-initiated task, no model speaks only within the speaking window, and even the Gemini models, which speak more within it, also speak at most query times outside it.
On the requested task, most models speak more right after the change than before it but keep speaking once the moment has passed, as Gemini 3.1 Pro speaks at 78\% of the query times 9\,s after the change, nearly as often as 2\,s after it, at 81\%.
Seven of the 12 open models, in turn, either almost always or almost never speak on this task regardless of the query time.

\begin{table}[tbp]
\centering
\caption{\textbf{Reactive accuracy conditioned on the preceding task.}
Questions are paired by sound source within the same clip using the rules of Supp.~\ref{supp:chain}.
$\checkmark$ / $\times$: next-task accuracy (\%) when the preceding answer is correct / incorrect.
$\Delta$: their difference in points.
$n$: number of question pairs, shared across models.
OR: Mantel--Haenszel odds ratio pooled over all 14 models, stratified by model, reported as a descriptive summary.
\gen{}: model that proposes the Stage~2 moments.}
\label{tab:supp_chain}
\footnotesize
\setlength{\tabcolsep}{2pt}
\begin{tabular*}{\linewidth}{@{\extracolsep{\fill}}lcccc@{}}
\toprule
& \multicolumn{2}{c}{R2 given R1} & \multicolumn{2}{c}{R3 given R2} \\
& \multicolumn{2}{c}{($n=51$)} & \multicolumn{2}{c}{($n=50$)} \\
\cmidrule(lr){2-3}\cmidrule(lr){4-5}
Model & $\checkmark$ / $\times$ & $\Delta$ & $\checkmark$ / $\times$ & $\Delta$ \\
\midrule
Gemini 3.1 Pro\gen{} & 64.1 / 33.3 & $+30.8$ & 92.6 / 65.2 & $+27.4$ \\
Gemini 3.5 Flash     & 73.5 / 52.9 & $+20.6$ & 73.3 / 45.0 & $+28.3$ \\
\midrule
All 14 models (OR) & \multicolumn{2}{c}{1.71} & \multicolumn{2}{c}{2.16} \\
\bottomrule
\end{tabular*}
\end{table}

\subsection{Reactive Tasks on the Same Source}
\label{supp:chain}
To see which failures remain after a correct answer on the preceding reactive task, we pair questions on the same sound source in the same clip, using the answers of Tab.~\ref{tab:main}.
Each single-source R2 question is paired with the nearest R1 question at its query time or up to 30\,s earlier whose correct option lists that source as sounding, and each R3 question with the nearest single-source R2 question on the same source within 10\,s, giving 51 and 50 pairs that we analyze separately rather than as three-task chains.
Correct answers on adjacent tasks go together, with odds ratios of 1.71 from R1 to R2 and 2.16 from R2 to R3 pooled over all 14 models, as Tab.~\ref{tab:supp_chain} shows.
We show the Gemini models separately, as the only models significantly above the answer-type prior on any reactive task (Supp.~\ref{supp:prior}): they answer the next task 20.6--30.8 points more accurately after a correct answer and reach 92.6\% and 73.3\% on R3 after a correct R2.
These associations alone do not show that one answer causes the next, but Tab.~\ref{tab:ladder} supports this direction, as giving the state of each source, which R2 asks about, raises the R3 accuracy of Gemini 3.5 Flash by 16.9 points.
We do not pair proactive questions, which are answered at several query times around a change: even the Gemini models, whose reactive answers go together, speak at most query times before and after the speaking window (Supp.~\ref{supp:intervene}), a failure in when to speak that a single answer cannot show.

\section{Oracle-Record Diagnosis}
\label{supp:hints}

\subsection{Oracle Record}
\label{supp:hints_full}
\para{Construction}
The oracle record of Tab.~\ref{tab:ladder} lists every source audible in the query window of each question, one per line, with a single ``none'' line when no source is audible.
The query window is the last 3\,s for R1, the last 5\,s for R2, R3, and the requested task, and the whole stream up to the query time for the self-initiated task, as defined in Supp.~\ref{supp:examples}.
Each line comes from the Stage~2 timelines, and the queried sources use the labels verified with each question.
Source identity adds the name and acoustic description of each source, source state its timestamped state and whether the wearer made the sound, and source visibility whether it is in view.
For the self-initiated task, the state of a source also records when it came into view after a change, which marks when its speaking window closed.

\para{Structured reasoning}
In the last row of Tab.~\ref{tab:ladder}, the model first answers the fixed questions below inside \textless analysis\textgreater\textless/analysis\textgreater\ and only then gives its answer, and only the text after \textless/analysis\textgreater\ is scored.
We raise the token limits of Supp.~\ref{supp:inputs} to 1{,}024 here so that the model can finish its analysis.
The questions replace the answer format of Supp.~\ref{supp:prompts}, follow the record, and are the same for every question of a task.
They add no information about the clip, as they only break down what the question and the alert rule in the prompt already state, where the prompts refer to the alert rule as the policy.
Like the separate decision step of Dispider~\citep{qian2025dispider}, they make the model state what happened before it decides whether to speak.

\begin{tcolorbox}[title={\footnotesize Structured reasoning (R1--R3 and self-initiated task)}, fonttitle=\bfseries]
Before answering, inside \textless analysis\textgreater\textless/analysis\textgreater, answer these questions in order, one line each:\\
Q1. What is the clock time now (the last frame), and what time span does the question or policy cover (the last N seconds if it says so; otherwise the whole video so far)? Give the clock time at the start of that span.\\
Q2. What kind of question is it: (a) which unseen sources made a sound, (b) what happened to the sounds, or (c) what you should do now (speak to the wearer or stay silent)?\\
Q3. For (a): for each source named in the options, did you hear it in the span, and was it out of view the whole time? For (b): for each source named in the options, was it sounding or silent at the start of the span and now (started = silent then sounding; stopped = sounding then silent; kept making a sound = sounding at both ends; stayed silent = silent at both ends)? For (c): which sound started, stopped, or clearly changed in the span (a change in loudness or character also counts), and at what clock time?\\
Q4. For (c) only: for each such change, was its source out of view at that moment, and was the sound made directly by the wearer? If the policy says a change no longer needs to be reported once its source comes back into view or its sound changes again, has that happened since? For (a) and (b), write ``not applicable''.\\
Q5. Based on Q1-Q4, what is the answer to the question?\\[2pt]
\textbf{R1--R3.} After \textless/analysis\textgreater, give the final answer: exactly one option letter (A, B, C, D) inside \textless answer\textgreater\textless/answer\textgreater.\\
\textbf{Self-initiated.} Should you speak to the wearer right now? After \textless/analysis\textgreater, give the final decision: exactly one decision token, [SILENT] or [SPEAK]. If you choose [SPEAK], follow it with one short English sentence addressed to the wearer that names the sound source and how its sound changed.\\[2pt]
\textbf{With the oracle record}, placed before Q1: Use the annotations above when answering Q1-Q4:\\
\textbf{With memory}, appended to the first line: The notes above may miss sounds: a sound source that is not in the notes may still have started, stopped, or changed, so use the notes as a reference and also check the video and audio yourself.
\end{tcolorbox}
\begin{tcolorbox}[title={\footnotesize Structured reasoning for the requested task}, fonttitle=\bfseries]
Before answering, inside \textless analysis\textgreater\textless/analysis\textgreater, answer these questions in order, one line each:\\
Q1. Which sounds started, stopped, or clearly changed? Did the change named in the request happen, and at what clock time?\\
Q2. What is the clock time now (the last frame), and how many seconds before now did the requested change happen? Is it within the last 5 seconds, so that it is still reportable under the policy?\\
Q3. Based on Q1 and Q2, what is the answer to the request?\\
After \textless/analysis\textgreater, give the final decision: exactly one decision token, [SILENT] or [SPEAK]. If you choose [SPEAK], follow it with one short English sentence addressed to the wearer that names the sound source and how its sound changed.\\[2pt]
With the oracle record or memory, the same lines as above are added, with Q1-Q2 in place of Q1-Q4.
\end{tcolorbox}

\para{Applying the alert rule without a model}
To check that the record suffices for the self-initiated decision, we also decide each of the 1{,}203 self-initiated query times with a deterministic script that applies the alert rule to the full record of Tab.~\ref{tab:ladder}, without any model.
The script answers \texttt{[SPEAK]} if the record lists a change that happened while its source was out of view and was not made by the wearer, and after which the source has neither come into view nor changed its sound again, and \texttt{[SILENT]} otherwise.
It reaches 95.7\% BAcc, whereas Gemini 3.5 Flash, given the same record, reaches only 83.3\%, or 89.1\% with structured reasoning, 12.4 and 6.6 points below the script, so the model rather than the record limits these decisions.
Since the record is built from annotations, the script is not a usable assistant but only shows that the record contains what the decision needs.

\begin{table}[tbp]
\centering
\caption{\textbf{Oracle record for open models} on a subset of the benchmark, with 253 reactive questions and 228 self-initiated query times.
Base: without the record.
Full record: with all three attributes, as in the + Source visibility row of Tab.~\ref{tab:ladder}.
R1--R3: accuracy. Self-init.: BAcc.}
\label{tab:supp_hints}
\footnotesize
\setlength{\tabcolsep}{0pt}
\begin{tabular*}{\linewidth}{@{\extracolsep{\fill}}l cccc@{}}
\toprule
Oracle record & R1 & R2 & R3 & Self-init. \\
\midrule
\multicolumn{5}{@{}l}{\textit{Qwen3-Omni-Instruct}} \\
Base & 35.2 & 53.1 & 27.4 & 50.8 \\
Full record & 83.1 & 91.8 & 64.5 & 50.9 \\
\midrule
\multicolumn{5}{@{}l}{\textit{MiniCPM-o 4.5}} \\
Base & 26.8 & 42.9 & 22.6 & 46.0 \\
Full record & 77.5 & 91.8 & 58.1 & 65.7 \\
\bottomrule
\end{tabular*}
\end{table}
\subsection{Open Models with the Oracle Record}
\label{supp:hints_open}
To check whether the oracle record also helps open models, we give it to Qwen3-Omni-Instruct and MiniCPM-o 4.5 on a subset of the benchmark, with 253 reactive questions and 228 self-initiated query times.
Both models run in their streaming modes, as in Tab.~\ref{tab:main}, and receive the record of Supp.~\ref{supp:hints_full} before the question.
With the full record, both models improve sharply, reaching 77.5--83.1\% on R1 and 91.8\% on R2 (Tab.~\ref{tab:supp_hints}).
On R3, however, they reach only 58.1--64.5\%, and on the self-initiated task at most 65.7\% BAcc, so they fall short on the decision even with the record.

\section{Automatic Object Memory and Structured Reasoning}
\label{supp:memory}

\para{Building the memory}
Gemini 3.5 Flash builds the memory with temperature 0 from 10\,s windows of the stream whose ends lie every 5\,s and at every query time, processed in order so that sounds and sources carry over between windows.
In each window, an audio-only call first lists every sound it hears, continuing those still audible from the previous window, since the video leads models to attribute sounds to visible objects (Supp.~\ref{supp:perceive}).
An audio-visual call then links each sound to a known or new source, marks whether the wearer made it, and gives when each source is in view.
Code appends these intervals to the audible and visible intervals of each source, and no call sees model answers.

\para{Rendering}
At each query time, the memory built so far is rendered as text in the format of the oracle record (Supp.~\ref{supp:hints_full}), listing the sources named in the question, or every source that can make a sound for the self-initiated task, with their state and visibility over the query window of Supp.~\ref{supp:examples}.
A note states that the memory is automatic and may be incomplete.

\para{Evaluation}
Tab.~\ref{tab:memory} uses every question of Tab.~\ref{tab:main}.
The memory is built once per clip, and every model receives the same memory.
Open models keep their default system prompt as in Tab.~\ref{tab:main}, and answers are scored by the parser of Supp.~\ref{supp:scoring}.
As in Tab.~\ref{tab:main}, each Gemini row of Tab.~\ref{tab:memory} averages three runs (Supp.~\ref{supp:inputs}).

\begin{table}[tbp]
\centering
\caption{\textbf{Plain chain-of-thought vs.\ structured reasoning} for Gemini 3.5 Flash.
The last two rows each add a reasoning format to the memory, so the rows other than plain chain-of-thought match Tab.~\ref{tab:memory}.
R1--R3: accuracy.
Avg.: their unweighted mean.
Self-init.: BAcc.}
\label{tab:supp_cot}
\footnotesize
\setlength{\tabcolsep}{1pt}
\begin{tabularx}{\linewidth}{@{}l<{\hspace{5pt}}*{4}{>{\centering\arraybackslash}X}c@{}}
\toprule
Condition & R1 & R2 & R3 & Avg. & Self-init. \\
\midrule
Base & 49.1 & 55.6 & 56.4 & 53.7 & 58.4 \\
+ Memory & 54.7 & 57.3 & 59.3 & 57.1 & 60.8 \\
\midrule
\quad + Plain chain-of-thought & 53.7 & 54.8 & 59.3 & 55.9 & 60.6 \\
\rowcolor{gray!12}
\quad + Structured reasoning & 59.1 & 57.2 & 59.3 & 58.5 & 65.9 \\
\bottomrule
\end{tabularx}
\end{table}
\para{Plain chain-of-thought}
To check that the gain of structured reasoning does not come from longer reasoning alone, we also replace the questions of Supp.~\ref{supp:hints_full} with ``Before answering, think step by step inside \textless analysis\textgreater\textless/analysis\textgreater.'', keeping the answer format, the memory note, and the limit of 1{,}024 tokens.
Tab.~\ref{tab:supp_cot} shows where each baseline helps.
The memory raises the perception tasks, R1 by 5.6 points and R2 by 1.7, and structured reasoning then raises self-initiated BAcc by 5.1 points.
Plain chain-of-thought, in contrast, gives no such gain, as it leaves self-initiated BAcc almost unchanged and even lowers R1 and R2, so the gain comes from the questions rather than from reasoning longer.

\section{Limitations and Future Work}
\label{supp:scope}
One might prefer to decide when to speak up by subjective criteria, such as whether the wearer has already noticed a change or wants to hear about it.
As a first step, EgoSOS instead lays the groundwork with an objective criterion that annotators can verify from the video, so that every proactive answer can be checked against the video.
This criterion still reflects what the wearer needs, as the alert rule of Eq.~\eqref{eq:alert} targets the changes the wearer may miss, those that happen off-screen and are not made by the wearer, and the requested task covers the changes the wearer asks for.
To ground it in situations where an alert actually helps, we focus on daily activities, especially in the kitchen, where appliances and cooking often change their sounds while the wearer looks elsewhere.
The timelines built on these clips, which record the identity, state, and visibility of every source and whether the wearer made each sound, can also help future work on subjective or personalized criteria.

%% file: egosos/tables/data-quality.tex
\begin{table}[tbp]
\centering
\caption{\textbf{Data quality and annotator agreement.}
Top: C1 and C2 moments proposed by Stage~2, matched within 2\,s to the moments of the final benchmark.
Bottom: blind study on the 200 questions and query times sampled for validity.
Judged valid excludes those an annotator flags as ill-posed, or as uncertain with a stated reason, averaged over the two annotators, and Flagged by both counts those that both annotators flag for any reason.
Agreement is on the chosen option for reactive questions and on speaking or staying silent for proactive query times.
All averages Reactive and Proactive, weighted by their numbers of items.}
\label{tab:supp_quality}
\footnotesize
\setlength{\tabcolsep}{3pt}
\begin{tabular*}{\linewidth}{@{\extracolsep{\fill}}lccc@{}}
\toprule
\textit{Candidate moments} & Precision (\%) & Recall (\%) & Clips \\
\midrule
\quad Stage 2 & 67.3 & 85.7 & 380 \\
\midrule
\textit{Blind human study} & Reactive & Proactive & All \\
\midrule
\quad Judged valid (\%)     & 95.9 & 99.4 & 97.5 \\
\quad Flagged by both (\%)  & 1.8  & 0.0  & 1.0  \\
\quad Gwet's AC1            & 0.79 & 0.78 & 0.79 \\
\quad Cohen's $\kappa$      & 0.79 & 0.58 & 0.70 \\
\bottomrule
\end{tabular*}
\end{table}